%% file: main.tex
\pdfoutput=1
\documentclass{article}

\usepackage[T1]{fontenc}
\usepackage{wrapfig}
\usepackage{iclr2027_conference,times}
\usepackage{booktabs}
\usepackage{colortbl}
\usepackage{graphicx}
\usepackage{subcaption}
\usepackage{float}
\usepackage{microtype}
\usepackage{multirow}
\usepackage{siunitx}
\usepackage{xcolor}
\usepackage{hyperref}
\usepackage{url}
\usepackage{alltt}
\usepackage{textcomp}
\usepackage{amsmath}
\usepackage{amsthm}
\usepackage{amssymb}
\usepackage{tikz}
\usepackage{pgfplots}
\usepackage{algorithm}
\usepackage[noend]{algpseudocode}
\usepackage{enumitem}
\pgfplotsset{compat=1.18}
\usepgfplotslibrary{fillbetween}
\usetikzlibrary{calc,positioning,fit,backgrounds,arrows.meta}

\newcommand{\formal}{\textsc{Formal}}
\newcommand{\nat}{\textsc{English}}
\newcommand{\branchproof}{\textsc{BranchProof}}
\newcommand{\passk}[1]{pass@#1}
\newcommand{\ctrl}{\textsc{Baseline}}
\newcommand{\longdoc}{\textsc{LongDoc}}

\definecolor{formalcol}{RGB}{40,104,178}
\definecolor{natcol}{RGB}{34,139,94}

\newif\ifrevision \revisionfalse
\newcommand{\rev}[1]{\ifrevision{\color{blue}#1}\else#1\fi}
\newenvironment{revblock}{\ifrevision\color{blue}\fi}{}

\iclrfinalcopy

\newcommand{\codeurl}{https://github.com/Thiggel/Spinning-Straw-into-Gold}
\newcommand{\hfurl}{https://huggingface.co/collections/flaitenberger/spinning-straw-into-gold-6b05f61d73d00487840ef9a6}
\newcommand{\hflink}{\href{\hfurl}{Hugging Face collection}}
\newcommand{\codelink}{\href{\codeurl}{github.com/Thiggel/Spinning-Straw-into-Gold}}
\newcommand{\dataurl}{https://huggingface.co/datasets/flaitenberger/SpinningStrawIntoGold-SFT-Mixtures}

\title{Spinning Straw into Gold: Small Amounts of Synthetic Derivations Improve Reasoning in Instruction-Tuned Models}

\author{Filipe Laitenberger\textsuperscript{1},
Dawid Kopiczko\textsuperscript{2},
Patrick Haller\textsuperscript{1},
Yuki Asano\textsuperscript{2},
Alan Akbik\textsuperscript{1}\\
\small
\textsuperscript{1} Humboldt-Universität zu Berlin \ \ \ \ \textsuperscript{2} Fundamental AI Lab, University of Technology Nuremberg\\
\small
Correspondence to: \texttt{filipe.laitenberger@hu-berlin.de}
}

\begin{document}
\maketitle

\begin{abstract}
Synthetic instruction-tuning data is usually written by another language model. We study the opposite extreme, multi-hop deduction problems and solutions written by a short program, which are correct by construction and contain no world knowledge. Replacing 5-40\% of an instruction-tuning mixture with such documents raises the accuracy of Qwen2.5-7B on ProofWriter at depth 3 by up to 15 points, above Qwen2.5-14B and 32B trained on the same corpus, and by up to 6.4 points on FOLIO, 6.7 on the multi-step subtasks of BIG-Bench Hard and 4.4 on GPQA-Diamond, while general benchmarks stay mostly unchanged. With 1\% of the mixture, 93-98\% of the model's derivations for held-out 25-step problems are correct, against 0.3\% for the baseline. The same number of additional model-written reasoning examples gains at most a fifth as much. Procedural traces without logic recover much of the ProofWriter and FOLIO gain, whereas the gain on held-out generator problems and most of the gain on web of lies need the deduction data. With English derivations the ProofWriter gain holds on six models from three families, and the direct-answer gains persist through reinforcement learning on math. Since such data needs neither a teacher model nor human annotation, program-written procedures could play a larger role in future instruction-tuning corpora.

\vspace{8pt}\noindent{\small Code: \href{https://github.com/Thiggel/Spinning-Straw-into-Gold}{github.com/Thiggel/Spinning-Straw-into-Gold}\hfill Data and models: \href{\hfurl}{Hugging Face}\par}
\end{abstract}

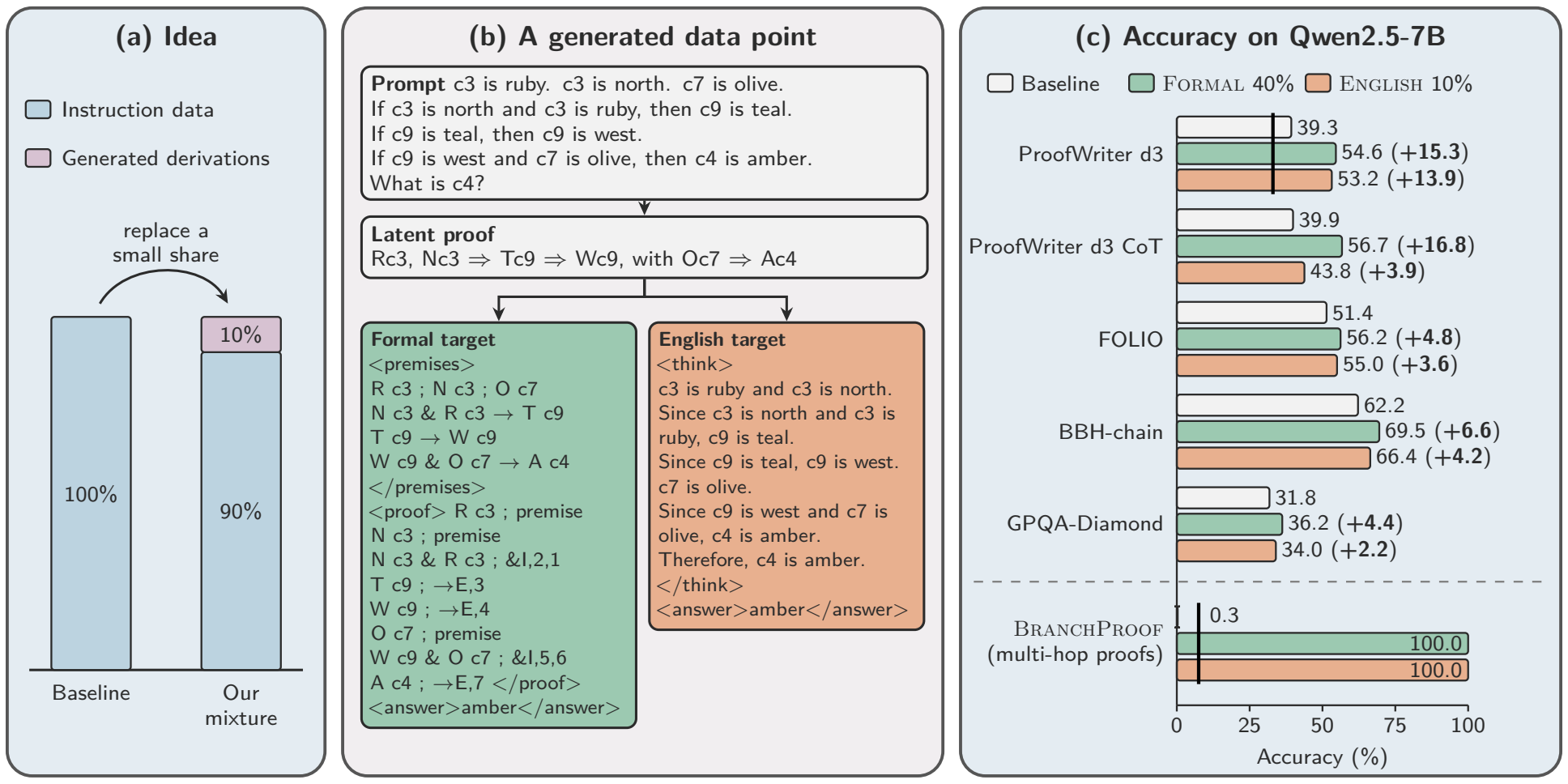
\begin{figure}[!h]
\centering
\resizebox{0.91\textwidth}{!}{\input{fig_overview}}
\caption{(a) We replace a share of an instruction-tuning mixture with generated derivations. (b) Each generated problem has a latent proof, which is written out either as a formal proof (\formal{}) or in English (\nat{}). (c) Accuracy of Qwen2.5-7B after fine-tuning on the baseline mixture and on mixtures with 40 percent \formal{} or 10 percent \nat{}. \branchproof{} is the share of held-out problems solved with an accepted derivation. Black ticks mark the Qwen2.5-14B baseline.}
\label{fig:overview}
\end{figure}

\section{Introduction}

Synthetic data has become a standard ingredient in the training of language
models. Textbook-style corpora \citep{gunasekar2023textbooks,
eldan2023tinystories, abdin2024phi4}, rephrased web documents
\citep{maini2024rephrasing, maini2025beyondweb, su2025nemotroncc} and
prompted expansions of a seed corpus \citep{yang2025synthetic} improve
downstream performance, but the synthetic text is nearly always written by
another language model, so its quality is bounded by the knowledge of that model, and repeated training on it narrows the output distribution \citep{shumailov2024collapse, dohmatob2025strong}.

Synthetic data can also be produced by a program, for instance by a generator of a few
hundred lines that samples a multi-hop deduction problem, solves it by forward
chaining and writes out the solution, which yields documents that are correct
by construction and unlimited in number. Such corpora have been used to
evaluate the reasoning of language models \citep{clark2020transformers,
tafjord2021proofwriter, saparov2023language} and to train models on deduction
in isolation \citep{morishita2023fld, morishita2024alt}, but their value as an
ingredient of general instruction tuning is unclear, since the documents
contain no world knowledge. If such data is useful there, it provides post-training data that can be produced in any amount without a teacher model or human annotation, and at negligible cost, since the 40{,}000 derivations of our largest mixture take about two minutes to generate on a single CPU core.

We show that such data improves a general instruction-tuned model on
deduction and multi-step benchmarks. We fine-tune base models on an instruction mixture
of fixed size in which a fraction of the examples is replaced by generated
derivations, written as a formal proof with numbered lines or as English
sentences (Section~\ref{sec:method}). On Qwen2.5-7B \citep{qwen2025qwen25},
replacing 5 to 40 percent of the mixture improves accuracy on ProofWriter
\citep{tafjord2021proofwriter} at depth 3 by up to 15.3 points, on FOLIO \citep{han2024folio} by up to 6.4 points and on the
multi-step subtasks of BIG-Bench Hard by up to 6.7 points, while BIG-Bench Hard
as a whole gains 1.6 to 2.7 points. On ProofWriter this places Qwen2.5-7B about 20 points above the Qwen2.5-14B and 32B baselines trained on the same corpus, and with derivations Qwen2.5-3B exceeds the Qwen2.5-7B baseline. At the same time, the 25 percent formal and 10 percent English mixtures change
18 further benchmarks by less than 3 points. With 1 percent of the mixture
Qwen2.5-7B writes derivations at chain length 25 that are accepted by a symbolic checker
on 93 (formal) and 98 percent (English) of held-out problems, against at most 0.3 percent for
the baselines below 14B.

To find out which part of the data produces the gain, we replace the same
rows with the answers alone, the derivations with shuffled lines, further
reasoning examples from the instruction corpus, and procedural traces of
column addition, sorting, base conversion and run-length encoding, which a
program generates like our derivations but which contain no logic
(Section~\ref{sec:ablations}). Program-written data of both kinds outperforms further reasoning data from the instruction corpus, since the same number of such examples gains 2.1 points on ProofWriter, against 11.6 with the formal derivations and 8.5 with the procedural traces. The procedural traces already provide most of the gain
on ProofWriter, FOLIO and object tracking, so programs that write out their intermediate steps are a source of post-training data beyond deduction.
The deduction data adds the reasoning-prompt accuracy gain on held-out
generator problems (19.9 to 73.3 points, none with the traces) and most of the
formal gain on web of lies (12.7 against 5.9 points). We
relate the gains to two effects visible in the model outputs: on web of lies the model carries an
intermediate value through the chain with fewer errors, and on ProofWriter the derivations correct an answer bias of the baseline, which
asserts the claim in three cases out of four. The gains are largest on tasks in which the answer is obtained by propagating a truth value or a state along a chain, and knowledge and language tasks keep their accuracy, so the data can be added to an existing instruction mixture at little cost.

Our contributions are the following.
\begin{revblock}
\begin{enumerate}[leftmargin=*,nosep]
\item Replacing a small fraction of an instruction mixture with
program-generated deduction data improves deduction and multi-step benchmarks
on Qwen2.5-7B, leaves general benchmarks mostly unchanged and keeps its direct-answer gains through reinforcement learning on math. With the English rendering ProofWriter improves on five dense models from three families, 1 percent of the mixture suffices to learn the derivation procedure, and the procedure is learned on four instruction corpora
(Sections~\ref{sec:results} to~\ref{sec:corpus}).
\item With content ablations we show that most of the gain on ProofWriter, FOLIO and object tracking comes from
program-generated traces of intermediate steps in general, and that the gains on held-out derivations and web of lies come from the
deduction data (Section~\ref{sec:ablations}).
\item We relate the gains to the carrying of an intermediate value (web of lies)
and the correction of an answer bias (ProofWriter) (Section~\ref{sec:discussion}).
\end{enumerate}
\end{revblock}

\section{Related work}

\paragraph{Synthetic data in pretraining and post-training.} Synthetic text
written by language models forms a large part of the pretraining corpus of
Phi-4 \citep{abdin2024phi4} and SmolLM2 \citep{benallal2025smollm2}, rephrases
web text at scale \citep{maini2024rephrasing, su2025nemotroncc}, and its
scaling behaviour has been studied systematically \citep{kang2025demystifying}.
Upsampling a domain at the end of pretraining \citep{blakeney2024sparkjoy,
liu2025midtraining, wang2025octothinker} and the composition of the
instruction mixture \citep{lambert2025tulu, olmo2025olmo2} have large effects
on downstream performance, which motivates our replacement design, and the
limited amount of human text \citep{villalobos2024position} and the
degradation caused by training on model output \citep{shumailov2024collapse,
dohmatob2025strong} motivate sources that involve no model.

\paragraph{Abstract and procedural data.} Pretraining on music or on
artificial languages transfers to natural language \citep{papadimitriou2020music,
chiang2022transferability, wu2022insights}, summarisation can be learned from
nonsense text \citep{krishna2021nonsense}, and pretraining on formal languages
imparts inductive biases that help later language learning
\citep{hu2025circuits}. \citet{jiang2026proceduralpretraining} warm up
language models on procedurally generated sequences,
\citet{lacombe2026reasoningcore} provide procedural generators for symbolic
training, and \citet{ruis2025procedural} find that the pretraining documents
that most influence a model's reasoning show a procedure. We study such
procedural data as a small component of the instruction tuning of a
pretrained model.

\paragraph{Synthetic deduction data.} Program-generated deduction problems
have been used to test language models \citep{clark2020transformers,
tafjord2021proofwriter, saparov2023language, saparov2023ood, zhu2024dyval}
and to train them. FLD and ALT \citep{morishita2023fld, morishita2024alt}
train on synthetic logic corpora in a dedicated training stage, whereas we replace a small share of a fixed-size instruction mixture, LogiPT \citep{feng2024logipt} trains
a model to emulate a solver, \citet{xia2025formallogic} study whether formal
logic can be learned from data, and \citet{zhang2023paradox} show that models
trained on deduction data can learn statistical shortcuts, a concern we
address by manipulating the proofs. \citet{zhou2025finelogic} compare symbolic
and English supervision on matched problems, \citet{kabra2026synthetic} show
that reinforcement learning on rule-generated multi-hop data improves
real-world multi-hop benchmarks, and recent reinforcement learning work uses
synthetic puzzles with verifiable answers as environments
\citep{xie2025logicrl, liu2025synlogic, chen2025enigmata,
stojanovski2025reasoninggym}. In contrast, in our work the generated data is a small
replacement within an ordinary instruction mixture, the evaluation covers
general benchmarks, and the analysis is directed at the source of the gain.

\paragraph{Answer biases in tuned models.} Instruction-tuned models acquire
response biases that are separable from their underlying competence
\citep{ouyang2022training}, negation remains difficult for language models
\citep{kassner2020negated, hosseini2021understanding, truong2023language},
and shortcut learning is a general concern for trained models
\citep{geirhos2020shortcut}. We locate one such bias and show which training
data corrects it.

\section{Method}
\label{sec:method}

\begin{revblock}
We fine-tune a base model on an instruction mixture of fixed size in which a
share $p$ of the examples is replaced by derivations that a program generates
and checks (Algorithm~\ref{alg:method} in Appendix~\ref{sec:main-exp-details}), using a generator of deduction
problems, two renderings of each solution and a checker that serves only for
evaluation. Appendix~\ref{sec:midtrain-detail} inserts the same data during
midtraining, a stage of continued next-token training on documents before instruction tuning.

\paragraph{Generator.}
\label{sec:data}
Each problem is a ground deduction over Horn clauses. For a sampled chain
length $D$, the problem is built in $D$ layers, where each layer introduces
fresh constants that do not occur in any other layer and is connected to the
previous layer by rules whose antecedent is either one unary atom or a
conjunction of two. Every layer also receives distractor rules, which are
locally coherent but do not lead to the target atom. The question in the
prompt is which of four candidate predicates holds of the last constant, and the
correct answer follows from the premises by $D$ rounds of implication
elimination and conjunction introduction. Constants are named $c_0, c_1, \dots$ and predicates are
colour, direction and tree words, so that the documents contain no world
knowledge. To verify the construction, we computed the full Horn closure of
1{,}000 training and 2{,}000 evaluation problems with a separate solver and
found exactly one derivable candidate in each
(Appendix~\ref{sec:generator-eval}). The problems belong to a narrow fragment
of logic, conjunction and implication over unary atoms without negation,
disjunction, quantifiers or an "unknown" label. ProofWriter is also template-generated but has negation and an "unknown" label, and the generator's format appears in no benchmark other than \branchproof{}.
\end{revblock}

\paragraph{Renderings.}
In the formal rendering (Figure~\ref{fig:overview}) the constants and
predicate symbols are declared first, the premises are stated as implications
between atoms, and the proof is given as numbered lines annotated with the
rule ($\&$I for conjunction introduction, $\rightarrow$E for modus ponens) and the earlier lines that justify it, while the English rendering states
the same premises and proof as ordinary sentences. Since the prompt, the
answer and the proof graph are shared, a comparison between the renderings
measures the effect of the notation alone. The training documents have chain
lengths of up to 25 and at most 7{,}700 tokens.

\begin{revblock}
\paragraph{Checker and replacement.}
A derivation is accepted by a forward-chaining checker, which plays no part in training, if every line is licensed by
the premises or earlier lines and it ends in the target atom, with English lines first translated
into the formal syntax by a deterministic parser. To build a mixture with share $p$, we replace a
uniformly sampled fraction $p$ of the $N$ instruction examples with
derivations, so every mixture has the same size and number of steps as the baseline. We release the code and the generator (\codelink) and training mixtures and checkpoints (\hflink).

\end{revblock}

\section{Experimental setup}
\label{sec:setup}

\subsection{Training}

Our main instruction corpus is Dolci \citep{olmo2025olmo2}, the
post-training corpus of OLMo 3, from which we draw 100{,}000 single-turn
examples, and Section~\ref{sec:corpus} repeats the main comparison on Tulu~3, SmolTalk and OpenHermes-2.5.
Each base model is fine-tuned on each mixture for one epoch with a global
batch of 128 sequences and a context window of 8{,}192 tokens, which fewer
than 0.5 percent of the examples exceed. In the main experiment, Qwen2.5-7B is trained at
shares of 1, 5, 10 and 25 percent with each rendering and with \formal{} +
\nat{}, which combines both renderings and names the rendering in each prompt, and the formal rendering also at 30, 40 and 50 percent. \rev{Results are means over training seeds, and Appendix~\ref{sec:seed-ci} gives their standard deviations.} We also train the
baseline and the English rendering at 5 and 10 percent on 25{,}000, 50{,}000
and 200{,}000 examples, and Qwen2.5-3B, Qwen2.5-14B,
Llama-3.1-8B and OLMo-2-7B at the 5 percent formal and 10 percent English
shares, and Qwen2.5-32B at both shares. All models are base models, which keeps the instruction tuning
identical across conditions, and Appendix~\ref{sec:main-exp-details} gives the
remaining hyperparameters.

\subsection{Evaluation}
\label{sec:eval}

The evaluation covers ProofWriter under the open-world assumption at
inference depths 1, 3 and 5 with a direct answer and with chain of thought (CoT),
FOLIO with a direct answer, GPQA-Diamond and BIG-Bench Hard (three-shot) with
chain of thought, and the three multi-hop question answering datasets of
LongBench. On held-out generator problems at chain lengths 5 to 25, which we
call \branchproof{}, the model is prompted in its training format and the
score is the fraction of problems with an accepted derivation and a correct answer. Nine general benchmarks, among them GSM8K
\citep{cobbe2021training}, MMLU and HumanEval \citep{chen2021evaluating},
\rev{and 18 further knowledge, reading, instruction-following,
language-modelling and logic benchmarks} are described in
Appendix~\ref{sec:breadth}. No item of ProofWriter, FOLIO or BIG-Bench Hard shares an eight-gram
with a training derivation.

BBH-chain averages the eight subtasks of BIG-Bench Hard in which the answer is
obtained by propagating a truth value or a state along a sequence of steps,
namely web of lies, the three object-tracking subtasks, the three
logical-deduction subtasks and formal fallacies, and GPQA-quant consists of
the 73 items of GPQA-Diamond that contain a number with a physical unit or
ask for a value, ratio or factor (Appendix~\ref{sec:metrics}). Both subsets are
exploratory, defined by the form of the item alone, and Table~\ref{tab:main} also reports
BIG-Bench Hard and GPQA-Diamond in full. \rev{Since
these rows overlap, we summarise each mixture by a task-level average, the
mean change over ProofWriter, FOLIO, BIG-Bench Hard, GPQA-Diamond and
multi-hop question answering, each first averaged over its rows in
Table~\ref{tab:main}. Without the two subset rows and web of lies this average
changes from 6.3 to 4.5 points for the formal rendering at 25 percent and from
4.2 to 3.6 for the English rendering at 10 percent, and the best share of each rendering in Table~\ref{tab:main} stays the same.}

\section{Results}
\label{sec:results}

\subsection{Main results}

Table~\ref{tab:main} reports Qwen2.5-7B across the replaced share, and
Figure~\ref{fig:overview} shows the formal rendering at 40 percent, after which its gains flatten, and the
English rendering at 10 percent, its best share by task-level gain. The BBH-chain value at 40 percent in the
figure comes from the second evaluation in Table~\ref{tab:share}, with its own baseline of 62.9 percent.
\rev{With either rendering at 5 or 10 percent, every direct-answer ProofWriter row and every FOLIO,
BIG-Bench Hard and GPQA-Diamond row of Table~\ref{tab:main} is higher except web of lies with the
English rendering at 5 percent, and the multi-hop question answering datasets
change by $-0.7$ to $+3.1$ points of F1 (Appendix~\ref{sec:multihop-table}).}
On ProofWriter the English rendering at 10 percent improves accuracy by 6.3,
13.9 and 10.2 points at depths 1, 3 and 5, and the formal rendering at 5
percent by 5.3, 10.7 and 7.7 points. Similarly, FOLIO improves by 6.4 points with the
formal rendering at 5 percent. On BIG-Bench Hard the formal rendering at 10
percent improves the macro average by 2.7 points, mostly through the eight chain
subtasks, which improve by 6.7 points (6.9 with both renderings at 5 percent) while the other 19 move by about 1
point, and web of lies, the subtask closest in form to the generated data,
improves by 10.4 points with the formal rendering at 5 percent
(Appendix~\ref{sec:bbh-table}). GPQA-Diamond improves by 4.0 points (standard error 1.2) with
the formal rendering at 25 percent. \rev{In an exploratory analysis, when each item's accuracy is pooled as one condition over all runs trained with derivations and compared with the pooled baseline runs, 46 of the 73
quantitative items improve and 19 worsen (sign test $p=0.001$),
whereas 48 of the other 125 items improve and 42 worsen ($p=0.60$,
Appendix~\ref{sec:metrics}).}

\input{tab_main}

\rev{On Qwen2.5-7B the general benchmarks and, for the two main mixtures, 18 further benchmarks
(Appendices~\ref{sec:general-table} and~\ref{sec:breadth}) change by less than
3 points except HumanEval, which loses up to $4.3$ points with the formal rendering at 25 percent, and BIG-Bench Hard as a whole improves by
1.6 to 2.7 points at shares of 5 to 25 percent.}

\rev{At chain length 25 the baseline writes an
accepted derivation on 0.3 percent of \branchproof{} problems and the model
trained with 1 percent derivations on 93.2 percent with the formal and 98.3
percent with the English rendering, and from 5 percent upward both single
renderings exceed 99 percent}, whereas accuracy on the other benchmarks
improves by about 1 point at 1 percent and reaches most of its value at 5
percent, and with the formal rendering the gains grow further up to a share of 40
percent (Table~\ref{tab:share}). At 40 percent ProofWriter at depth 3 improves by 15.3 points with a direct
answer and by 16.8 with chain of thought, FOLIO by 4.8 and GPQA-Diamond by 4.4 points, while GSM8K,
MMLU and HellaSwag change by at most 1.2 points, ARC-Challenge rises by 3.2 to 3.4 points and
HumanEval falls by 3.0 points. At 50 percent the ProofWriter and FOLIO gains stay at this level and
GPQA-Diamond returns to within one point of the baseline. Against a retrained baseline, the
40 percent models gain 15.9 points on ProofWriter at depth 3, 7.9 on GPQA-Diamond, 6.6 on BBH-chain,
2.4 on BIG-Bench Hard and 2.1 on FOLIO. The \formal{} + \nat{} mixtures gain \rev{3.1 to 4.1 points on the task-level average.}

Under a requested chain of reasoning on ProofWriter the baseline gains only
0.6 points, the formal rendering at 25 percent gains $14.3 \pm 2.9$ points, and the
English rendering stays below its direct answer at every share.

Between 25{,}000 and 200{,}000 examples in the mixture, replacing 5 or 10
percent with English derivations raises the average accuracy at every size
(Table~\ref{tab:size} in Appendix~\ref{sec:moved}).

\input{tab_share}

\paragraph{Reinforcement learning after fine-tuning.}
We continue the baseline, the formal mixture at 25 percent and the English mixture at 10
percent with 500 steps of GRPO \citep{shao2024deepseekmath} on math problems
with verifiable answers, three GRPO runs per mixture (Appendix~\ref{sec:grpo}). After GRPO
the formal and English mixtures still lead the baseline by $10.6 \pm 2.5$ and $8.3 \pm 3.9$ points
on ProofWriter, by 3.9 and 2.8 points on FOLIO and by 1.4 and 1.6 points on
BIG-Bench Hard, close to their leads after fine-tuning, so the direct-answer gains persist through the reinforcement learning that commonly follows instruction tuning. On ProofWriter with
chain of thought, however, GRPO raises the baseline by 15.2 points and all
three models end between 60.7 and 62.3 percent, so this gain does not
persist.

\subsection{Model families and scales}
\label{sec:families}

\input{tab_family}
Table~\ref{tab:family} repeats the experiment on Qwen2.5-3B, Qwen2.5-14B,
Llama-3.1-8B and OLMo-2-7B with both renderings. \rev{The baselines below 14B
write an accepted derivation on at most 0.3 percent of problems and the 14B
baseline on 7.5 percent at chain length 25 by reasoning in prose, while every
Qwen and Llama model trained with derivations writes accepted derivations on
96.8 to 100 percent. In contrast, OLMo-2 acquires the procedure only in part, deriving on
about a fifth of the problems at chain lengths 5 and 25 with the English
rendering and on 0.2
percent with the formal rendering.}

The English rendering raises ProofWriter accuracy on every model, by 3.2
points on Qwen2.5-3B, 10.6 on Qwen2.5-14B, 15.5 on Llama-3.1-8B and 10.8 on
OLMo-2-7B, and the formal rendering by 3.9, 10.7 and 6.2 points on the Qwen
models from 3B to 14B and by 3.0 points on Llama-3.1-8B, whereas it lowers
accuracy on OLMo-2 by 12.2 points. On these models FOLIO and GPQA-Diamond move by at most 3 points, except for 4.5 points on GPQA-Diamond on
Qwen2.5-14B. On ProofWriter the derivations do more than model size: with derivations Qwen2.5-3B reaches 42.1 percent at depth 3 and exceeds the Qwen2.5-7B baseline (39.3), and Qwen2.5-7B reaches 53.2 (English, 10 percent) and 54.6 percent (formal, 40 percent), about 20 points above the Qwen2.5-14B and 32B baselines (33.0 and 33.6), which score below the 7B baseline on this benchmark. On \branchproof{}, Qwen2.5-3B with derivations solves 97 to 100 percent of the problems against 7.5 percent for the Qwen2.5-14B baseline. Appendix~\ref{sec:prior-runs} reports repeated runs of these models. On Qwen2.5-32B (Appendix~\ref{sec:moved}) the gain at depth 3
shrinks to 3.6 (formal) and 4.7 points (English), against 10.7 and 13.9 on
Qwen2.5-7B, accuracy on held-out generator problems with a reasoning prompt rises from 30.4 to 97.6 and 97.2 percent, FOLIO and BIG-Bench Hard change by at most 1.4 points, and GPQA-Diamond falls by 8.2 points with the English rendering. In an earlier run the mixture-of-experts
OLMoE-1B-7B loses 26.2 and 33.0 points at depth 3 with the formal and English
renderings (Appendix~\ref{sec:prior-runs}), so the gain does not extend to
every architecture.

\rev{On the domain-specialised Qwen2.5-Math-7B and Qwen2.5-Coder-7B
(Appendix~\ref{sec:prior-runs}), ProofWriter depth 3 gains $14.9 \pm 0.4$
points on the Coder and $3.3 \pm 1.8$ on the Math model with the formal
rendering and $1.7 \pm 0.1$ and $4.9 \pm 4.4$ points with the English
rendering. HumanEval on the Coder model falls by $4.0 \pm 0.4$ (formal) and
$6.1 \pm 0.9$ (English) points. In a second evaluation of the same checkpoints the English loss falls from 6.7 to 1.4 points when the derivations replace only rows without code (4.7 to 3.1 for \formal{}), so much of this loss comes from the removed code rows (Appendix~\ref{sec:coder-codekeep}).}

\subsection{Other instruction corpora}
\label{sec:corpus}
Table~\ref{tab:corpus} repeats the experiment with 100{,}000 single-turn
examples of Tulu 3 \citep{lambert2025tulu}, SmolTalk \citep{benallal2025smollm2} and
OpenHermes-2.5 \citep{teknium2023openhermes} in place of Dolci. With the formal rendering at 40 percent the
model writes accepted derivations on at least 99.8 percent of held-out problems on every
corpus. On SmolTalk and OpenHermes the same mixture raises ProofWriter
with chain of thought by 5.9 and 4.6 points, BIG-Bench Hard by 7.7 and 2.6 points and FOLIO by 1.0 and 2.8 points, and on
Tulu 3 FOLIO gains 3.9 points at 40 and 5.1 at 25 percent.

With a direct answer, ProofWriter at depth 3 reaches a similar level on all four corpora after
training with derivations (54.6 to 57.2 percent at a share of 40 percent), whereas the
baselines range from 39.3 to 61.3 percent. The change therefore depends on the
baseline and is $+15.3$ points on Dolci, $+1.8$ on Tulu 3, $+0.7$ on OpenHermes
and $-4.5$ on SmolTalk. The corpora leave the baseline with different answer biases. For example, the
baseline answers "true" on 77 percent of the depth-3 items after Dolci and "false" on 82 percent after Tulu 3, and
5 percent of formal derivations moves the answers toward the labels on both, by 19 and 12 points.

\input{tab_corpus}

\subsection{Ablations}
\label{sec:ablations}

\begin{revblock}
\paragraph{Content ablations.}
To test whether the gains need the deduction content or follow from any
replacement of instruction rows, we replace the rows of the formal mixture at
25 percent and the English mixture at 10 percent with the answers alone, the
derivations with shuffled lines, procedural traces of column addition,
selection sort, base conversion and run-length encoding that contain no
logic, and further reasoning examples from Dolci (Table~\ref{tab:ablations}).
The procedural traces recover most of the ProofWriter, FOLIO and
object-tracking gain, so this part of the transfer does not need logic
content, whereas the same number of further Dolci reasoning examples gains 2.1 and 0.6 points on ProofWriter, a fifth or less of the gain from the derivations, and the answers alone recover about 40 percent of it. However, \branchproof{} CoT accuracy (held-out problems, reasoning prompt) rises by 19.9 and 73.3 points
after the formal and English mixtures and does not rise after the procedural traces, while the answers alone reach about
the 25 percent of a random choice among the four candidates. Web of lies gains 12.7 points with the
formal mixture against 5.9 with the traces, so these gains depend on the
deduction data, while BIG-Bench Hard as a whole gains 1.7 to 2.0 points with
the mixtures and 1.9 with the traces. HumanEval falls under most ablations but rises with the ordered and shuffled English derivations, which remove the same rows, so removed code explains this loss in part.

\input{tab_controls}
\end{revblock}

\paragraph{Shuffled lines.}
\rev{Shuffling the lines of every training derivation preserves every token,
the length and the conclusion and destroys only the order of the steps. In
fine-tuning (Table~\ref{tab:ablations}) the shuffled derivations keep the
ProofWriter, FOLIO and web of lies gains of both renderings and the \branchproof{} CoT gain with the formal rendering ($+30.9$), lose about
half of the latter with the English rendering ($+36.4$ against $+73.3$),
and lose the object-tracking gain with both. In midtraining, shuffled English
derivations keep 7.8 of the 12.6-point ProofWriter gain and reduce the FOLIO
gain from 4.4 to 1.5 points (Table~\ref{tab:shuffle} in
Appendix~\ref{sec:moved}). The order of the lines
thus matters for object tracking and for English derivations on held-out problems, whereas the web-of-lies and formal held-out gains need the derivation lines in any order, and the ProofWriter gain in fine-tuning needs neither the order nor, given the procedural traces, logic content.}

\paragraph{Training depth.}
Trained on 5-hop proofs, the model writes accepted formal derivations on 99.8
percent of 5-hop problems but on only 13.3 percent of the 15-hop problems, whereas
training on proofs of up to 25 hops keeps it above 99 percent everywhere,
\rev{and with training bands of 5 and 15 hops English derivations extend further beyond the band than
formal ones} (Table~\ref{tab:depth} in Appendix~\ref{sec:moved}).

\paragraph{Derivations alone.}
Trained on derivations alone, the model writes accepted derivations on every
generator problem and scores zero on every benchmark, since it answers every
question with the opening token of a derivation
(Appendix~\ref{sec:alone-table}).

\section{Discussion}
\label{sec:discussion}

\subsection{Answer distribution}
\label{sec:prior}

Each ProofWriter item consists of a theory and a claim with the gold label true, false or unknown,
and Table~\ref{tab:mechanism} splits the decidable items (gold label true or false) by the polarity of
the claim and the gold label. The baseline answers only 17.2 percent of the
negated false claims correctly, against 67.9 percent of the positive false claims. The derivations move the answer
distribution toward the gold labels, and at the 25 percent share accuracy on
negated false claims rises by 39.7 points to 56.9 percent, while \rev{accuracy
on both kinds of true claim falls by about 8 points and accuracy on positive
false claims is unchanged. At depth 3, recall of "false" rises from 21 to 54
(formal, 5 percent) and 56 percent (English, 10 percent), recall of "true"
changes from 73 to 66 and 72 percent, and balanced accuracy rises from 33.5 to
41.2 and 43.9 percent (Appendix~\ref{sec:seed-ci}), while recall of "unknown"
stays at or below 7 percent in these three models although 17 percent of the depth-3
items and about half of the depth-1 items carry this label.} FOLIO shows the
same pattern, with the false and uncertain items gaining and the true
\rev{items losing up to 4.6 points.} Since a rule that answers "true" to affirmative and "false" to negated claims would score 74.0 percent at depth 3, far above every model, the trained models do not answer by polarity alone, and on negated claims the gap in "false" answers between gold labels false and unknown, which requires deciding whether the positive atom is derivable, grows from 6.6 to 16.5 (English) and 18.0 points (formal, Table~\ref{tab:negsel}). Log-likelihood scoring and perturbation tests on the midtrained models
(Appendices~\ref{sec:probe-table} and~\ref{sec:perturbation}) show that the change is mostly a shift of
the decision margin, the log-likelihood difference between "true" and "false", on negated claims, and that most added "false" answers of the
formal rendering depend on the premises. Dividing each model's likelihood of an answer by its mean over items of the
other depths, a correction of the answer prior \citep{zhao2021calibrate}, keeps
68 and 66 percent of the gain of the formal and English mixtures (log-likelihood scoring, Appendix~\ref{sec:probe-table}).

\input{fig_mech}

\rev{Across eight runs, accuracy at depth 3 rose when training moved the answer distribution toward the gold one and fell otherwise (Pearson $r=-0.73$, partly coupled by construction), and on two further models the relation held except for the formal mixture on Qwen2.5-Math-7B (Table~\ref{tab:prior-oos}), while the distance of the untrained model does not predict the gain ($r=0.34$, Appendix~\ref{sec:prior-runs}).} Part of the ProofWriter gain thus consists of correcting a label bias that the instruction corpus leaves in the model, and since this bias differs between instruction corpora (Section~\ref{sec:corpus}), the size of the gain depends on the corpus to which the derivations are added. The label correction accounts for only part of the gain, since training on the same problems and answers without derivations, which keeps the answer distribution of the mixture, gains 4.4 and 4.0 points on ProofWriter with a direct answer against 11.6 and 9.1 with derivations, while procedural traces without any true, false or unknown labels gain 8.5 and 8.7 points (Table~\ref{tab:ablations}).

\subsection{Intermediate values in multi-step tasks}
\label{sec:procedure}

Web of lies, the subtask of BIG-Bench Hard closest in form to the generated
data, states for five people whether they tell the truth given the previous
person, so that the answer is obtained by propagating a truth value along the
chain. The formal rendering at 10 percent improves it by 12.1 points and the
English rendering \rev{by at most 2.1} points at any share. Reading the value
the model writes for every person, we find the baseline correct at the third
step on 98 percent of items and at the fourth on 92 percent, against 99 and 98
percent for the model trained with 10 percent formal derivations (Figure~\ref{fig:steps}
and Table~\ref{tab:steps} in Appendix~\ref{sec:wol-table}). Every model answers correctly on 99.9 to 100 percent of the items on which all intermediate values are correct and on at most 9 percent of the others, so the retained value accounts for the gain
(example in Appendix~\ref{sec:moved}).

\rev{The tasks that gain share this structure with the generated data, since
their answer is obtained by carrying a truth value or a state through a chain
of dependent steps, and on ProofWriter and FOLIO a correction of the label
distribution adds to this. Logic benchmarks without such a chain, however, gain little,
with mean changes between $-1.9$ and $+1.8$ points on LSAT, LogiQA, MuSR and
the formal-logic subset of MMLU (Appendix~\ref{sec:breadth}), so the transfer is targeted to chained inference.}

\subsection{Notation}

\rev{On Qwen2.5-7B the formal rendering gives the larger task-level gain, 6.3
points at 25 percent against at most 4.2 for English, improves further up to a share of 40 percent and leads on web of lies, while the English rendering needs only 10 percent for most of the ProofWriter gain.
On the other families, however, only the English rendering improves ProofWriter on
every dense model and keeps writing accepted derivations past the trained chain
lengths in the mixtures, so we treat it as the safer default.}

\section{Limitations}
\label{sec:limits}

The ProofWriter gain could reflect familiarity with the generator's format. However, the gain lies mostly in negated claims, which the derivations never contain, most "false" answers added by the formal mixture
vanish when the supporting premises are removed
(Appendix~\ref{sec:perturbation}), and FOLIO, BIG-Bench Hard and GPQA-Diamond
share no notation with the generator. Procedural traces shift negated claims toward "false" as much (Table~\ref{tab:negsel}), so this part of the gain is not specific to logic. We cannot yet say why OLMo-2 loses accuracy, and the gain is smaller where the baseline is stronger (Qwen2.5-32B, a 25k mixture, Tulu 3, OpenHermes), with a loss on direct-answer ProofWriter on SmolTalk. HumanEval falls by up to 4.3 points (6.1 on Qwen2.5-Coder-7B), partly through removed code rows. Mixtures hold at most 200{,}000 examples, and reinforcement learning covers only math. \rev{FLD at the same share gains less on ProofWriter (+4.3 against +9.1)
and more with CoT (+12.3 against +0.4, Appendix~\ref{sec:fld}). We did not test ALT or
derivations written by a model.}

\section{Conclusion}

Deduction data written by a program improves an instruction-tuned model on deduction and multi-step benchmarks when it replaces a small fraction of the instruction mixture, while most general benchmarks change by less than 3 points. Part of the gain, a correction of the answer distribution, also follows from procedural traces, while the gain on held-out problems and most of the gain on web of lies come only with the deduction data. Such data is correct by construction and can be produced in any amount without a teacher model or human annotation. As human-written text becomes scarcer, program-written procedures could therefore take a larger share of instruction-tuning corpora, and arithmetic, the execution of algorithms and planning are further candidates.

\subsection*{Reproducibility statement}

The code, the data generator, the training configurations and the evaluation scripts are available at \url{\codeurl}. Training mixtures, including those of the content ablations, and fine-tuned checkpoints of Qwen2.5-7B, Qwen2.5-Math-7B and Qwen2.5-Coder-7B are available at \url{\hfurl}. Appendix~\ref{sec:repro} describes the contents of the repository, Appendix~\ref{sec:main-exp-details} lists the hyperparameters, and Appendix~\ref{sec:metrics} gives the prompts and the scoring of every benchmark.

\subsection*{Ethics statement}

The training data studied here is written by a program and contains
no personal data, no world knowledge and no text written by people or by
language models apart from the instruction corpora, which are publicly released.
We do not see ethical concerns beyond those of instruction tuning of language models in general.

\subsection*{AI use statement}

In this work we used generative AI tools for writing and debugging the data generators, the training
and evaluation scripts and the analysis code, for tabulating results, and
for editing the text of the manuscript under the direction of
the authors. We also used them to check the bibliography, and every entry
was subsequently verified against its DOI by the authors. We have not used
generative AI tools for generating research ideas, and no model-written
text or code enters the training data, which is written by the program
described in Section~\ref{sec:data}. All AI-assisted code was reviewed and
tested by the authors, every number in the paper was checked against the
evaluation outputs, and all text was reviewed and revised by the authors.
We take responsibility for the final content of this work, including text,
claims and artifacts produced with the aid of generative AI.

\subsubsection*{Acknowledgments}

The authors gratefully acknowledge the scientific support and HPC resources provided by the Erlangen National High Performance Computing Center (NHR@FAU) of the Friedrich-Alexander-Universit\"at Erlangen-N\"urnberg (FAU) under the NHR project c107fa. NHR funding is provided by federal and Bavarian state authorities. NHR@FAU hardware is partially funded by the German Research Foundation (DFG) -- 440719683.
The authors gratefully acknowledge the computing time granted by the Resource Allocation Board and provided on the supercomputers Lise and Emmy/Grete at NHR@ZIB and NHR@G\"ottingen as part of the NHR infrastructure. The calculations for this research were conducted with computing resources under the project bem00089.
The authors gratefully acknowledge the computing time provided to them at the NHR Center NHR4CES at RWTH Aachen University (project number p0029271). This is funded by the Federal Ministry of Research, Technology and Space, and the state governments participating on the basis of the resolutions of the GWK for national high performance computing at universities (\url{https://go-nhr.de/our-partners}).
The authors gratefully acknowledge the computing time made available to them on the high-performance computer Capella at the NHR Center of TU Dresden. This center is jointly supported by the Federal Ministry of Research, Technology and Space of Germany and the state governments participating in the NHR (\url{https://www.nhr-verein.de/unsere-partner}).

\bibliographystyle{iclr2027_conference}
\bibliography{references}

\newpage
\appendix
\section{Reproducibility}\label{sec:repro}

\rev{The code, the data generator, the training configurations and the evaluation
scripts are released at \url{\codeurl}. One script regenerates the training mixtures of the main comparison and of the content ablations and the evaluation splits from fixed seeds, and the README
gives the training and evaluation commands and the benchmarks behind each table.
The dataset at \url{\dataurl} contains the baseline mixture, the mixtures with 5 and 25 percent formal and 10 percent English derivations, the content ablations at the same shares, the FLD mixture, the mixtures that keep the code rows or add the derivations to the full baseline, and the problem generator as a Python package. The collection at \url{\hfurl} links this dataset and the fine-tuned checkpoints of Qwen2.5-7B, Qwen2.5-Math-7B and Qwen2.5-Coder-7B. Section~\ref{sec:method}
describes the data and Section~\ref{sec:setup} the training and evaluation
setup.}

\input{appendix_details}
\input{appendix_moved}
\input{appendix_extra}

\end{document}

%% file: fig_overview.tex
\definecolor{figline}{HTML}{2B2B2B}%
\definecolor{figblue}{HTML}{BCD3E0}%
\definecolor{figbluebg}{HTML}{E4ECF2}%
\definecolor{figorange}{HTML}{E8B08F}%
\definecolor{figorangebg}{HTML}{F8EDD8}%
\definecolor{figgreen}{HTML}{9CC9B1}%
\definecolor{figpurple}{HTML}{D7C2D2}%
\definecolor{figgrey}{HTML}{F2F2F2}%
\definecolor{figgreybg}{HTML}{F1EEF0}%
\newcommand{\figtag}[1]{\mbox{\textless#1\textgreater}}%
\begin{tikzpicture}[
  font=\fontfamily{lmss}\selectfont\scriptsize,
  line width=0.8pt,
  panel/.style={rounded corners=8pt, line width=1.0pt, draw=figline!80},
  ptitle/.style={font=\fontfamily{lmss}\selectfont\bfseries\small, text=figline},
  box/.style={draw=figline, rounded corners=3pt, align=left, inner sep=3pt, text=figline},
  arr/.style={-{Stealth[length=4.5pt,width=4pt]}, draw=figline, line width=0.8pt},
  lab/.style={text=figline, inner sep=1.5pt},
  hbar/.style={draw=figline, line width=0.6pt, rounded corners=1pt},
  sw/.style={draw=figline, line width=0.6pt, rounded corners=1pt, minimum width=0.28cm, minimum height=0.2cm, inner sep=0pt},
]
\def\yb{0}\def\yt{8.7}
\begin{scope}
  \node[sw, fill=figblue] at (0.35,7.55) {};
  \node[lab, anchor=west, align=left] at (0.55,7.55) {Instruction data};
  \node[sw, fill=figpurple] at (0.35,7.0) {};
  \node[lab, anchor=west, align=left] at (0.55,7.0) {Generated derivations};
  \def\ybase{1.2}\def\h{4.0}
  \draw[figline, line width=0.8pt] (0.25,\ybase) -- (3.35,\ybase);
  \draw[hbar, fill=figblue] (0.5,\ybase) rectangle (1.4,\ybase+\h);
  \node[lab] at (0.95,\ybase+0.5*\h) {100\%};
  \draw[hbar, fill=figblue] (2.2,\ybase) rectangle (3.1,\ybase+0.9*\h);
  \draw[hbar, fill=figpurple] (2.2,\ybase+0.9*\h) rectangle (3.1,\ybase+\h);
  \node[lab] at (2.65,\ybase+0.45*\h) {90\%};
  \node[lab] at (2.65,\ybase+0.95*\h) {10\%};
  \draw[arr] (1.05,\ybase+\h+0.15) to[out=60,in=120] (2.5,\ybase+\h+0.15);
  \node[lab, align=center] at (1.8,\ybase+\h+0.85) {replace a\\small share};
  \node[lab, align=center, anchor=north] at (0.95,\ybase-0.1) {Baseline};
  \node[lab, align=center, anchor=north] at (2.65,\ybase-0.1) {Our\\mixture};
\end{scope}
\begin{scope}[xshift=3.8cm]
  \node[box, fill=figgrey, text width=6.2cm, anchor=north west] (P) at (0.2,8.05) {%
    \textbf{Prompt} c3 is ruby. c3 is north. c7 is olive.\\
    If c3 is north and c3 is ruby, then c9 is teal.\\
    If c9 is teal, then c9 is west.\\
    If c9 is west and c7 is olive, then c4 is amber.\\
    What is c4?};
  \node[box, fill=figgrey, text width=6.2cm, anchor=north west] (L) at (0.2,6.35) {%
    \textbf{Latent proof}\\Rc3, Nc3 $\Rightarrow$ Tc9 $\Rightarrow$ Wc9, with Oc7 $\Rightarrow$ Ac4};
  \draw[arr] (P.south) -- (L.north);
  \node[box, fill=figgreen, text width=2.9cm, font=\fontfamily{lmss}\selectfont\fontsize{6.5}{7.9}\selectfont, anchor=north west] (F) at (0.2,5.15) {%
    \textbf{Formal target}\\
    \figtag{premises}\\
    R c3 ; N c3 ; O c7\\
    N c3 \& R c3 $\rightarrow$ T c9\\
    T c9 $\rightarrow$ W c9\\
    W c9 \& O c7 $\rightarrow$ A c4\\
    \figtag{/premises}\\
    \figtag{proof} R c3 ; premise\\
    N c3 ; premise\\
    N c3 \& R c3 ; \&I,2,1\\
    T c9 ; $\rightarrow$E,3\\
    W c9 ; $\rightarrow$E,4\\
    O c7 ; premise\\
    W c9 \& O c7 ; \&I,5,6\\
    A c4 ; $\rightarrow$E,7 \figtag{/proof}\\
    \figtag{answer}amber\figtag{/answer}};
  \node[box, fill=figorange, text width=2.9cm, font=\fontfamily{lmss}\selectfont\fontsize{6.5}{7.9}\selectfont, anchor=north east] (E) at (6.6,5.15) {%
    \textbf{English target}\\
    \figtag{think}\\
    c3 is ruby and c3 is north.\\
    Since c3 is north and c3 is ruby, c9 is teal.\\
    Since c9 is teal, c9 is west.\\
    c7 is olive.\\
    Since c9 is west and c7 is olive, c4 is amber.\\
    Therefore, c4 is amber.\\
    \figtag{/think}\\
    \figtag{answer}amber\figtag{/answer}};
  \draw[arr] (L.south) -- ++(0,-0.2) -| (F.north);
  \draw[arr] (L.south) -- ++(0,-0.2) -| (E.north);
\end{scope}
\begin{scope}[xshift=10.8cm]
  \def\xz{2.45}\def\sc{0.033}
  \node[sw, fill=figgrey] at (0.45,7.85) {};  \node[lab, anchor=west] at (0.62,7.85) {Baseline};
  \node[sw, fill=figgreen] at (2.05,7.85) {}; \node[lab, anchor=west] at (2.22,7.85) {\formal{} 40\%};
  \node[sw, fill=figorange] at (4.05,7.85) {}; \node[lab, anchor=west] at (4.22,7.85) {\nat{} 10\%};
  \foreach \nm/\y/\b/\f/\e/\df/\de in {%
      ProofWriter d3/7.05/39.3/54.6/53.2/15.3/13.9,
      ProofWriter d3 CoT/6.0/39.9/56.7/43.8/16.8/3.9,
      FOLIO/4.95/51.4/56.2/55.0/4.8/3.6,
      BBH-chain/3.9/62.2/69.5/66.4/6.6/4.2,
      GPQA-Diamond/2.85/31.8/36.2/34.0/4.4/2.2} {
    \node[lab, anchor=east, align=right] at (\xz-0.08,\y) {\nm};
    \draw[hbar, fill=figgrey]   (\xz,\y+0.18) rectangle ++(\b*\sc,0.24);
    \draw[hbar, fill=figgreen]  (\xz,\y-0.12) rectangle ++(\f*\sc,0.24);
    \draw[hbar, fill=figorange] (\xz,\y-0.42) rectangle ++(\e*\sc,0.24);
    \node[lab, anchor=west] at (\xz+\b*\sc,\y+0.30) {\b};
    \node[lab, anchor=west] at (\xz+\f*\sc,\y) {\f{} (\textbf{+\df})};
    \node[lab, anchor=west] at (\xz+\e*\sc,\y-0.30) {\e{} (\textbf{+\de})};
  }
  \draw[black, line width=1.1pt] (\xz+33.0*\sc,7.05-0.46) -- (\xz+33.0*\sc,7.05+0.46);
  \draw[figline!60, dashed, line width=0.6pt] (0.15,2.2) -- (6.65,2.2);
  \def\y{1.5}
  \node[lab, anchor=east, align=right] at (\xz-0.08,\y) {\branchproof{}\\(multi-hop proofs)};
  \draw[hbar, fill=figgrey]   (\xz,\y+0.18) rectangle ++(0.3*\sc,0.24);
  \draw[hbar, fill=figgreen]  (\xz,\y-0.12) rectangle ++(100*\sc,0.24);
  \draw[hbar, fill=figorange] (\xz,\y-0.42) rectangle ++(100*\sc,0.24);
  \node[lab, anchor=west] at (\xz+7.5*\sc+0.06,\y+0.32) {0.3};
  \draw[black, line width=1.1pt] (\xz+7.5*\sc,\y-0.46) -- (\xz+7.5*\sc,\y+0.46);
  \node[lab, anchor=east] at (\xz+100*\sc,\y) {100.0};
  \node[lab, anchor=east] at (\xz+100*\sc,\y-0.30) {100.0};
  \draw[figline, line width=0.6pt] (\xz,0.8) -- (\xz,7.45);
  \draw[figline, line width=0.6pt] (\xz,0.8) -- (\xz+100*\sc,0.8);
  \foreach \t in {0,25,50,75,100} {
    \draw[figline, line width=0.6pt] (\xz+\t*\sc,0.8) -- ++(0,-0.07);
    \node[lab, anchor=north] at (\xz+\t*\sc,0.72) {\t};
  }
  \node[lab] at (\xz+50*\sc,0.2) {Accuracy (\%)};
\end{scope}
\begin{scope}[on background layer]
  \draw[panel, fill=figbluebg] (0,\yb) rectangle (3.6,\yt);
  \draw[panel, fill=figgreybg] (3.8,\yb) rectangle (10.6,\yt);
  \draw[panel, fill=figbluebg] (10.8,\yb) rectangle (17.6,\yt);
\end{scope}
\node[ptitle] at (1.8,8.35) {(a) Idea};
\node[ptitle] at (7.2,8.35) {(b) A generated data point};
\node[ptitle] at (14.2,8.35) {(c) Accuracy on Qwen2.5-7B};
\pgfresetboundingbox
\path[use as bounding box] ([xshift=-0.5pt]0,\yb-0.02) rectangle ([xshift=0.5pt]17.6,\yt+0.02);
\end{tikzpicture}%

%% file: tab_main.tex
\begin{table}[t]
\caption{Accuracy (\%) of Qwen2.5-7B when part of the instruction mixture is replaced with generated derivations, averaged over training seeds. The task-level average weights the five task families equally.}
\label{tab:main}
\begin{center}
\scriptsize
\setlength{\tabcolsep}{3pt}
\begin{tabular}{lccccccccccccc}
\toprule
 & & \multicolumn{4}{c}{\formal} & \multicolumn{4}{c}{\nat} & \multicolumn{4}{c}{\formal{} + \nat} \\
\cmidrule(lr){3-6}\cmidrule(lr){7-10}\cmidrule(lr){11-14}
Benchmark & Baseline & 1\% & 5\% & 10\% & 25\% & 1\% & 5\% & 10\% & 25\% & 1\% & 5\% & 10\% & 25\% \\
\midrule
PW d1        & 30.9 & \cellcolor{green!12}33.0 & \cellcolor{green!21}36.2 & \cellcolor{green!21}36.1 & \cellcolor{green!30}\textbf{41.0} & \cellcolor{green!8}31.7 & \cellcolor{green!18}35.1 & \cellcolor{green!25}37.3 & \cellcolor{green!30}40.0 & \cellcolor{red!7}30.6 & \cellcolor{green!13}33.2 & \cellcolor{green!26}37.4 & \cellcolor{green!14}33.6 \\
PW d3        & 39.3 & \cellcolor{green!9}40.5 & \cellcolor{green!30}50.0 & \cellcolor{green!30}48.7 & \cellcolor{green!30}52.0 & \cellcolor{green!9}40.3 & \cellcolor{green!30}48.3 & \cellcolor{green!30}\textbf{53.2} & \cellcolor{green!30}51.4 & \cellcolor{green!28}46.6 & \cellcolor{green!18}43.2 & \cellcolor{green!30}48.6 & \cellcolor{green!18}43.2 \\
PW d3 (CoT)  & 39.9 & \cellcolor{red!7}39.3 & \cellcolor{green!22}45.3 & \cellcolor{green!30}49.5 & \cellcolor{green!30}\textbf{54.1} & \cellcolor{red!13}37.5 & \cellcolor{green!18}44.1 & \cellcolor{green!17}43.8 & \cellcolor{green!27}47.0 & \cellcolor{red!11}38.4 & \cellcolor{red!6}39.8 & \cellcolor{red!11}38.4 & \cellcolor{red!17}36.4 \\
PW d5        & 41.2 & \cellcolor{red!9}40.0 & \cellcolor{green!29}48.9 & \cellcolor{green!23}47.1 & \cellcolor{green!30}\textbf{52.4} & \cellcolor{red!6}41.0 & \cellcolor{green!21}46.2 & \cellcolor{green!30}51.4 & \cellcolor{green!30}49.2 & \cellcolor{green!23}47.0 & \cellcolor{green!13}43.6 & \cellcolor{green!17}44.8 & \cellcolor{green!8}42.0 \\
FOLIO        & 51.4 & \cellcolor{green!10}53.0 & \cellcolor{green!25}\textbf{57.8} & \cellcolor{green!23}57.1 & \cellcolor{green!20}55.7 & \cellcolor{green!13}54.0 & \cellcolor{green!20}56.2 & \cellcolor{green!16}55.0 & \cellcolor{green!12}53.7 & \cellcolor{green!7}51.7 & \cellcolor{green!10}52.7 & \cellcolor{green!16}54.7 & \cellcolor{green!13}53.7 \\
BBH          & 65.0 & \cellcolor{green!9}66.2 & \cellcolor{green!12}67.2 & \cellcolor{green!14}\textbf{67.7} & \cellcolor{green!11}66.6 & \cellcolor{green!6}65.3 & \cellcolor{green!10}66.6 & \cellcolor{green!11}66.9 & \cellcolor{green!10}66.6 & \cellcolor{green!14}67.5 & \cellcolor{green!12}67.1 & \cellcolor{green!13}67.2 & \cellcolor{green!12}67.0 \\
BBH-chain    & 62.2 & \cellcolor{green!17}66.1 & \cellcolor{green!22}67.6 & \cellcolor{green!26}68.9 & \cellcolor{green!22}67.5 & \cellcolor{green!9}63.2 & \cellcolor{green!15}65.2 & \cellcolor{green!18}66.4 & \cellcolor{green!16}65.6 & \cellcolor{green!23}68.0 & \cellcolor{green!27}\textbf{69.1} & \cellcolor{green!26}69.0 & \cellcolor{green!25}68.5 \\
Web of lies  & 85.5 & \cellcolor{green!27}92.7 & \cellcolor{green!30}95.9 & \cellcolor{green!30}97.6 & \cellcolor{green!30}\textbf{98.1} & \cellcolor{red!10}84.1 & \cellcolor{red!9}84.5 & \cellcolor{green!12}87.5 & \cellcolor{green!12}87.6 & \cellcolor{green!29}93.2 & \cellcolor{green!30}94.8 & \cellcolor{green!30}95.6 & \cellcolor{green!30}97.2 \\
GPQA-Diamond & 31.8 & 31.8 & \cellcolor{green!11}33.8 & \cellcolor{green!7}32.2 & \cellcolor{green!21}35.9 & \cellcolor{green!10}33.3 & \cellcolor{green!16}35.4 & \cellcolor{green!12}34.0 & 31.8 & \cellcolor{green!23}37.4 & \cellcolor{green!26}\textbf{38.4} & \cellcolor{red!7}31.3 & \cellcolor{green!11}33.3 \\
GPQA-quant   & 22.8 & \cellcolor{green!7}23.3 & \cellcolor{green!21}27.9 & \cellcolor{green!17}26.5 & \cellcolor{green!30}35.6 & \cellcolor{green!17}26.5 & \cellcolor{green!25}29.2 & \cellcolor{green!27}30.1 & \cellcolor{green!24}28.8 & \cellcolor{green!30}\textbf{38.4} & \cellcolor{green!30}35.6 & \cellcolor{green!12}24.7 & \cellcolor{green!30}31.5 \\
HotpotQA     & 55.5 & \cellcolor{red!8}54.6 & \cellcolor{green!7}56.1 & \cellcolor{red!8}54.8 & \cellcolor{red!6}55.2 & \cellcolor{red!6}55.4 & \cellcolor{red!6}55.4 & \cellcolor{green!9}56.6 & \cellcolor{green!7}56.1 & 55.5 & \cellcolor{green!9}56.6 & \cellcolor{green!8}56.3 & \cellcolor{green!10}\textbf{56.7} \\
2WikiMQA     & 39.7 & 39.7 & \cellcolor{green!10}41.3 & \cellcolor{green!10}41.3 & \cellcolor{green!7}40.3 & \cellcolor{green!6}40.0 & \cellcolor{green!10}41.2 & \cellcolor{green!11}41.6 & \cellcolor{green!15}\textbf{42.7} & \cellcolor{green!11}41.4 & \cellcolor{red!7}39.5 & \cellcolor{green!8}40.5 & \cellcolor{green!8}40.3 \\
MuSiQue      & 31.1 & \cellcolor{green!6}31.3 & \cellcolor{green!10}32.7 & \cellcolor{red!6}31.0 & \cellcolor{green!7}31.6 & \cellcolor{green!9}32.2 & \cellcolor{green!15}\textbf{34.2} & \cellcolor{green!11}32.8 & \cellcolor{red!6}31.0 & \cellcolor{green!9}32.1 & \cellcolor{green!13}33.5 & \cellcolor{green!8}31.6 & \cellcolor{green!8}31.8 \\
\midrule
\rev{Task-level avg.\ gain} & --- & \cellcolor{green!6}\rev{$+1.2$} & \cellcolor{green!20}\rev{$+4.9$} & \cellcolor{green!18}\rev{$+4.5$} & \cellcolor{green!26}\rev{$+6.3$} & \cellcolor{green!6}\rev{$+1.1$} & \cellcolor{green!14}\rev{$+3.6$} & \cellcolor{green!17}\rev{$+4.2$} & \cellcolor{green!14}\rev{$+3.6$} & \cellcolor{green!16}\rev{$+4.0$} & \cellcolor{green!16}\rev{$+4.1$} & \cellcolor{green!12}\rev{$+3.1$} & \cellcolor{green!13}\rev{$+3.2$} \\
\midrule\midrule
\branchproof{} & 0.3 & 93.2 & 99.3 & 99.2 & 100.0 & 98.3 & 99.7 & 100.0 & 100.0 & 25.5 & 15.0 & 99.0 & 100.0 \\
\bottomrule
\end{tabular}
\end{center}
\end{table}

%% file: tab_share.tex
\begin{table}[t]
\caption{Larger shares of the formal rendering on Qwen2.5-7B with Dolci, accuracy in \%, means over training seeds. The right block is a second evaluation against a retrained baseline. The best value of each block is bold, and -- marks missing values.}
\label{tab:share}
\begin{center}
\scriptsize
\begin{tabular}{lccccc|cc}
\toprule
 & & \multicolumn{4}{c|}{\formal} & \multicolumn{2}{c}{Second evaluation} \\
\cmidrule(lr){3-6}\cmidrule(lr){7-8}
Benchmark & Baseline & 25\% & 30\% & 40\% & 50\% & Baseline & \formal{} 40\% \\
\midrule
PW d1 & 30.9 & \textbf{41.0} & 37.6 & 38.5 & 39.1 & 30.3 & \textbf{38.5} \\
PW d3 & 39.3 & 52.0 & 48.5 & 54.6 & \textbf{55.0} & 38.9 & \textbf{54.7} \\
PW d3 (CoT) & 39.9 & 54.1 & 51.5 & \textbf{56.7} & 54.7 & 42.9 & \textbf{55.7} \\
PW d5 & 41.2 & 52.4 & 47.6 & \textbf{55.6} & 55.3 & 41.1 & \textbf{55.3} \\
FOLIO & 51.4 & 55.7 & 55.8 & 56.2 & \textbf{56.5} & 53.5 & \textbf{55.7} \\
GPQA-Diamond & 31.8 & 35.9 & \textbf{36.2} & \textbf{36.2} & 32.5 & 28.0 & \textbf{35.9} \\
BBH & 65.0 & 66.6 & -- & \textbf{67.4} & -- & 65.0 & \textbf{67.4} \\
BBH-chain & 62.2 & 67.5 & -- & \textbf{69.5} & -- & 62.9 & \textbf{69.5} \\
Web of lies & 85.5 & 98.1 & -- & \textbf{98.3} & -- & 86.7 & \textbf{98.3} \\
\branchproof{} & 0.3 & \textbf{100.0} & \textbf{100.0} & \textbf{100.0} & 99.8 & 0.2 & \textbf{100.0} \\
\midrule
GSM8K & \textbf{77.0} & 76.8 & -- & 76.7 & -- & 75.5 & \textbf{76.7} \\
MMLU & \textbf{70.3} & 69.5 & 69.6 & 70.0 & 69.9 & \textbf{70.4} & 70.0 \\
ARC-C & 49.6 & 49.8 & 52.1 & \textbf{53.1} & 53.0 & 49.9 & \textbf{53.1} \\
LogiQA & 36.8 & 38.4 & 38.6 & \textbf{39.3} & 38.5 & 37.5 & \textbf{39.4} \\
HellaSwag & 73.2 & 73.6 & 73.6 & \textbf{73.8} & 73.7 & 73.4 & \textbf{73.7} \\
HumanEval & \textbf{66.8} & 62.8 & -- & 63.6 & -- & \textbf{66.7} & 63.6 \\
\bottomrule
\end{tabular}
\end{center}
\end{table}

%% file: tab_family.tex
\begin{table}[t]
\caption{Both renderings on further models, each against its own baseline, accuracy in \%. \formal{} replaces 5\% and \nat{} 10\% of the examples.}
\label{tab:family}
\begin{center}
\scriptsize
\setlength{\tabcolsep}{2pt}
\begin{tabular}{lcccccccccccc}
\toprule
 & \multicolumn{3}{c}{\branchproof{}} & \multicolumn{3}{c}{PW d3} & \multicolumn{3}{c}{FOLIO} & \multicolumn{3}{c}{GPQA-Diamond} \\
\cmidrule(lr){2-4}\cmidrule(lr){5-7}\cmidrule(lr){8-10}\cmidrule(lr){11-13}
Model & Base & \formal & \nat & Base & \formal & \nat & Base & \formal & \nat & Base & \formal & \nat \\
\midrule
Qwen2.5-3B   & 0.0 & 96.8 & \textbf{100.0} & 38.2 & \textbf{42.1} & 41.4 & 40.6 & 40.1 & \textbf{43.3} & \textbf{29.0} & 28.0 & 28.8 \\
Qwen2.5-7B   & 0.3 & 99.3 & \textbf{100.0} & 39.3 & 50.0 & \textbf{53.2} & 51.4 & \textbf{57.8} & 55.0 & 31.8 & 33.8 & \textbf{34.0} \\
Qwen2.5-14B  & 7.5 & 99.0 & \textbf{100.0} & 33.0 & 39.2 & \textbf{43.6} & 61.1 & \textbf{61.6} & 58.1 & 35.9 & 36.4 & \textbf{40.4} \\
Llama-3.1-8B & 0.0 & 99.5 & \textbf{100.0} & 33.3 & 36.3 & \textbf{48.8} & \textbf{51.2} & 48.5 & 48.3 & 24.7 & 25.8 & \textbf{26.3} \\
OLMo-2-7B    & 0.0 & 0.2 & \textbf{19.5} & 45.8 & 33.6 & \textbf{56.6} & 45.1 & \textbf{47.0} & 45.8 & \textbf{29.8} & 29.5 & 29.0 \\
\bottomrule
\end{tabular}
\end{center}
\end{table}

%% file: tab_corpus.tex
\begin{table}[t]
\caption{Qwen2.5-7B on four instruction corpora with part of the examples replaced by formal derivations, accuracy in \%, means over training seeds. -- marks missing values.}
\label{tab:corpus}
\begin{center}
\scriptsize
\begin{tabular}{llcccccc}
\toprule
Instruction corpus & Mixture & \branchproof{} & PW d3 & PW d5 & PW d3 (CoT) & FOLIO & BBH \\
\midrule
Dolci & baseline & 0.3 & 39.3 & 41.2 & 39.9 & 51.4 & 65.0 \\
 & 5\% \formal{} & 99.3 & 50.0 & 48.9 & 45.3 & \textbf{57.8} & 67.2 \\
 & 25\% \formal{} & \textbf{100.0} & 52.0 & 52.4 & 54.1 & 55.7 & 66.6 \\
 & 40\% \formal{} & \textbf{100.0} & \textbf{54.6} & \textbf{55.6} & \textbf{56.7} & 56.2 & \textbf{67.4} \\
\midrule
Tulu 3 & baseline & 0.0 & 53.6 & 58.0 & -- & 48.8 & -- \\
 & 5\% \formal{} & 66.4 & 54.6 & 57.9 & -- & 50.7 & -- \\
 & 25\% \formal{} & \textbf{100.0} & \textbf{56.3} & \textbf{58.4} & -- & \textbf{53.9} & 66.9 \\
 & 40\% \formal{} & \textbf{100.0} & 55.4 & 57.1 & 25.6 & 52.7 & 67.3 \\
\midrule
SmolTalk & baseline & 0.0 & \textbf{61.3} & \textbf{61.3} & 36.5 & 52.5 & 62.0 \\
 & 40\% \formal{} & \textbf{99.8} & 56.7 & 57.4 & \textbf{42.4} & \textbf{53.5} & \textbf{69.7} \\
\midrule
OpenHermes-2.5 & baseline & 0.0 & 56.5 & 57.5 & 33.7 & 53.2 & 64.6 \\
 & 40\% \formal{} & \textbf{100.0} & \textbf{57.2} & \textbf{60.5} & \textbf{38.3} & \textbf{56.0} & \textbf{67.2} \\
\bottomrule
\end{tabular}
\end{center}
\end{table}

%% file: tab_controls.tex
\begin{table}[t]
\caption{Content ablations on Qwen2.5-7B, change over the baseline in points, means over training seeds. Deriv.\ = derivations, AO = answers only, Shuf.\ = shuffled lines, Proc.\ = procedural traces, Dolci = further Dolci reasoning examples.}
\label{tab:ablations}
\begin{center}
\scriptsize
\setlength{\tabcolsep}{3pt}
\begin{tabular}{lc|ccccc|ccccc}
\toprule
 & & \multicolumn{5}{c|}{\formal{} 25\%} & \multicolumn{5}{c}{\nat{} 10\%} \\
Benchmark & Baseline & Deriv. & AO & Shuf. & Proc. & Dolci & Deriv. & AO & Shuf. & Proc. & Dolci \\
\midrule
PW direct            & 40.2 & $+11.6$ & $+4.4$ & $+13.0$ & $+8.5$ & $+2.1$ & $+9.1$ & $+4.0$ & $+13.0$ & $+8.7$ & $+0.6$ \\
PW CoT               & 42.5 & $+11.4$ & $+4.9$ & $+9.2$ & $+6.6$ & $+0.5$ & $+0.4$ & $+5.7$ & $-3.8$ & $+1.1$ & $-3.2$ \\
\branchproof{} CoT   & 12.1 & $+19.9$ & $+13.9$ & $+30.9$ & $-0.5$ & $-3.9$ & $+73.3$ & $+16.2$ & $+36.4$ & $-0.6$ & $-2.2$ \\
FOLIO                & 51.4 & $+4.3$ & $+1.5$ & $+5.3$ & $+3.9$ & $+1.8$ & $+3.6$ & $+2.8$ & $+3.6$ & $+3.9$ & $+1.6$ \\
BBH                  & 64.9 & $+1.7$ & $+0.9$ & $+0.8$ & $+1.9$ & $+0.8$ & $+2.0$ & $+1.6$ & $+1.1$ & $+1.9$ & $+0.8$ \\
BBH tracking         & 64.9 & $+8.3$ & $+3.5$ & $+1.6$ & $+7.2$ & $+4.7$ & $+6.5$ & $+5.2$ & $+1.7$ & $+7.4$ & $+5.0$ \\
Web of lies          & 85.5 & $+12.7$ & $+4.9$ & $+13.3$ & $+5.9$ & $-0.8$ & $+2.0$ & $+3.9$ & $+4.9$ & $+4.7$ & $+3.6$ \\
HumanEval            & 66.7 & $-4.3$ & $-2.8$ & $-1.8$ & $-3.3$ & $-1.8$ & $+2.0$ & $-1.6$ & $+1.8$ & $-1.4$ & $-1.2$ \\
IFEval               & 43.9 & $-2.0$ & $-1.4$ & $-1.4$ & $-2.7$ & $-1.5$ & $-0.9$ & $+1.4$ & $-1.5$ & $-1.3$ & $+1.0$ \\
\bottomrule
\end{tabular}
\end{center}
\end{table}

%% file: fig_mech.tex
\begin{figure}[t]
\definecolor{plaxis}{HTML}{A7B8C8}
\definecolor{plgrid}{HTML}{CFDDE8}
\definecolor{plbase}{HTML}{7C98A8}
\definecolor{plnat}{HTML}{D98B44}
\definecolor{plformlo}{HTML}{8DBFA0}
\definecolor{plformhi}{HTML}{3E7D5A}
\makeatletter
\begin{minipage}[t]{0.47\linewidth}
\def\@captype{table}
\vspace{0pt}
\caption{Accuracy by claim polarity and gold label on decidable ProofWriter items, depths 0 to 5, formal, in percent, means over training seeds. $P(\text{true})$ is the share of "true" over all 2500 items.}
\label{tab:mechanism}
\begin{center}
\footnotesize\setlength{\tabcolsep}{3.5pt}
\begin{tabular}{lccccc}
\toprule
      & \multicolumn{2}{c}{negated claim} & \multicolumn{2}{c}{positive claim} & \\
\cmidrule(lr){2-3}\cmidrule(lr){4-5}
Share & false & true & false & true & $P(\text{true})$ \\
      & {\scriptsize $n=785$} & {\scriptsize $n=67$} & {\scriptsize $n=112$} & {\scriptsize $n=789$} & \\
\midrule
0\%   & $17.2$ & $99.0$ & $67.9$ & $75.1$ & $73.6$ \\
1\%   & $24.1$ & $98.5$ & $64.9$ & $71.7$ & $69.2$ \\
5\%   & $50.1$ & $92.0$ & $83.0$ & $68.7$ & $56.5$ \\
10\%  & $49.6$ & $94.5$ & $77.4$ & $66.4$ & $55.2$ \\
25\%  & $56.9$ & $91.0$ & $67.9$ & $66.8$ & $50.2$ \\
\bottomrule
\end{tabular}
\end{center}
\end{minipage}\hfill
\begin{minipage}[t]{0.49\linewidth}
\def\@captype{figure}
\vspace{0pt}
\centering
\begin{tikzpicture}[font=\fontfamily{lmr}\selectfont]
\begin{axis}[
  width=\linewidth, height=4.3cm,
  xmin=0.85, xmax=5.15, ymin=84, ymax=101,
  xtick={1,2,3,4,5}, ytick={85,90,95,100},
  axis lines=left, axis line style={plaxis, line width=0.8pt, -},
  tick style={plaxis, line width=0.6pt}, tick align=outside,
  major tick length=2.5pt,
  grid=major, grid style={plgrid, dashed, line width=0.4pt},
  xlabel={Position along the chain},
  ylabel={Value still correct (\%)},
  title={Truth value retained on web of lies},
  title style={font=\fontfamily{lmr}\selectfont\small, yshift=-3pt},
  label style={font=\fontfamily{lmr}\selectfont\small}, tick label style={font=\fontfamily{lmr}\selectfont\footnotesize},
  every axis plot/.append style={line width=1.4pt, mark size=1.6pt},
  legend style={at={(0.03,0.04)}, anchor=south west, legend columns=1,
    draw=plaxis, line width=0.8pt, rounded corners=3pt, fill=white,
    font=\fontfamily{lmr}\selectfont\footnotesize, inner xsep=3pt, inner ysep=1.5pt, row sep=-1pt},
  legend cell align=left,
]
  \addplot [plbase, mark=*] coordinates {(1,100) (2,100.0) (3,98.1) (4,92.1) (5,85.5)};
  \addlegendentry{Baseline}
  \addplot [plnat, mark=*] coordinates {(1,100) (2,100.0) (3,98.4) (4,93.2) (5,87.5)};
  \addlegendentry{\nat{} 10\%}
  \addplot [plformlo, mark=*] coordinates {(1,100) (2,100.0) (3,98.7) (4,95.2) (5,92.8)};
  \addlegendentry{\formal{} 1\%}
  \addplot [plformhi, mark=*] coordinates {(1,100) (2,100.0) (3,99.3) (4,97.7) (5,97.6)};
  \addlegendentry{\formal{} 10\%}
\end{axis}
\end{tikzpicture}
\caption{Fraction of web of lies items on which the truth value the model
writes is still correct at each position of the chain, for Qwen2.5-7B, in
percent, over all 250 items. The y-axis is truncated.}
\label{fig:steps}
\end{minipage}
\makeatother
\end{figure}

%% file: appendix_details.tex
\section{Generated Data}
\label{sec:generator-eval}

\paragraph{Generator.} The generator samples a target path, assigns labels to
constants and predicates, then adds distractor branches that remain locally
coherent but do not derive the queried conclusion. In pseudocode:

\begin{verbatim}
sample target answer label
sample initial object state
for depth step in 1..D:
    sample active branch rule(s)
    derive next object state
    add coherent distractor rules for inactive branches
render one prompt
render the same latent proof as formal and English targets
\end{verbatim}

\paragraph{Uniqueness of the answer.}
Every metric compares a generated answer against one labelled answer, which
is only meaningful if the labelled answer is the sole one derivable from the
premises. Each example introduces fresh constants, so no constant is reused
across layers and no two branches can derive the same atom through reuse of
a state predicate. A preflight check computes the full Horn closure of
1{,}000 training instances and 2{,}000 evaluation instances with a solver
independent of the generator and records the number of candidate final
states derivable in each. The unique-answer rate is 1.0, the maximum number
of derivable candidates is 1, there are no generation failures, and answer
positions are balanced across the four candidates.

\paragraph{Trace grammar and checker.}
Formal traces contain four blocks, constants, predicates, premises and proof
lines, followed by a conclusion and an answer. A proof line contains a
formula and a rule justification such as premise retrieval or implication
elimination. The generated blocks are parsed by the checker, which verifies that each
proof line is licensed by earlier lines and premises. English traces use
controlled sentences for the same premises and proof steps, which a
deterministic translator maps back into the checker. The
formal surface is:

\begin{verbatim}
<formal>
<constants> CONST_DEF+ </constants>
<predicates> PRED_DEF+ </predicates>
<premises> FORMULA+ </premises>
<proof> PROOF_LINE+ </proof>
<conclusion> ATOM </conclusion>
<answer> LABEL </answer>

CONST_DEF  ::= CONST "=" LABEL
PRED_DEF   ::= PRED "x:" "x is" LABEL
ATOM       ::= PRED CONST
FORMULA    ::= ATOM | ATOM "&" ATOM "->" ATOM | ATOM "->" ATOM
PROOF_LINE ::= FORMULA "; R," REF
             | ATOM "; ->E," REF "," REF
             | ATOM "&" ATOM "; &I," REF "," REF
\end{verbatim}

Premises are numbered 1 to $k$ in order and proof lines continue from $k+1$, so \texttt{->E,3,8} applies the rule in premise 3 to the formula on line 8. In Figure~\ref{fig:overview}(b), R is written as "premise" and only the rule reference of $\rightarrow$E is shown. References must point to earlier proof lines or listed premises, so a line
cannot justify a future step. The answer is extracted from the final
\texttt{<answer>} field, and a generation without a well-formed final answer
is counted incorrect. Common checker failures are malformed block structure,
undeclared symbols, references to unavailable lines, applying implication
elimination to the wrong antecedent, and stopping before the queried
conclusion. English validation adds one further failure mode, in which the
controlled sentence must translate back into a formal step before the checker
can evaluate it.

\paragraph{A paired example.}
\label{sec:paired-example}
The prompt and the answer are identical within each pair. Training examples
contain more distractor premises and longer derivations, and the generator names the constants $c_0, c_1, \dots$ where the example writes a, b and c.

\begin{verbatim}
Prompt:
a is cobalt. a is east.
If a is east and a is cobalt, then b is maple.
If b is maple, then b is south.
If b is south and b is maple, then c is cedar.
What is c?
\end{verbatim}

\noindent\begin{minipage}[t]{0.48\linewidth}
\textbf{\formal{} target}
\scriptsize
\begin{verbatim}
<formal>
<constants> a = a b = b c = c </constants>
<predicates> Cx: x is cobalt Ex: x is east
Mx: x is maple Sx: x is south Dx: x is cedar
</predicates>
<premises> Ca Ea
Ea & Ca -> Mb
Mb -> Sb
Sb & Mb -> Dc </premises>
<proof> Ca ; R,1
Ea ; R,2
Ea & Ca ; &I,7,6
Mb ; ->E,3,8
Sb ; ->E,4,9
Sb & Mb ; &I,10,9
Dc ; ->E,5,11 </proof>
<conclusion> Dc </conclusion>
<answer> cedar </answer>
\end{verbatim}
\end{minipage}\hfill
\begin{minipage}[t]{0.48\linewidth}
\textbf{\nat{} target}
\scriptsize
\begin{verbatim}
<think>
a is cobalt. a is east.
Since a is east and a is cobalt, b is maple.
Since b is maple, b is south.
Since b is south and b is maple, c is cedar.
Therefore, c is cedar.
</think>
<answer> cedar </answer>
\end{verbatim}
\end{minipage}

\section{Training Details}
\label{sec:main-exp-details}

\input{alg_method}

Except in the size ablation of Table~\ref{tab:size}, every model is trained
full-parameter for one epoch on $10^5$ examples under
fully sharded data parallelism with gradient checkpointing, in bfloat16,
with a global batch of 128 sequences, a maximum sequence length of 8{,}192,
warmup ratio 0.03 and learning rate $5\times10^{-6}$. The learning rate is
the one used by our earlier instruction-tuning runs on the same corpus and
is held fixed across conditions. Configurations trained with several seeds are
reported as means over seeds, and their runs
differ only in the random seed, with only the final checkpoint kept. Before
training starts, the mixture is tokenized and the examples with a target that
would be cut by the sequence length are counted. The run aborts if that
count exceeds 0.5 percent, so that no condition trains on
derivations with their conclusions removed, and no run aborted. The second-corpus
runs use the same configuration, and the Qwen2.5-32B runs shard it with FSDP
over four nodes of four H100 GPUs.

\section{Evaluation Details}
\label{sec:metrics}

\paragraph{Prompts and scoring.} ProofWriter and FOLIO are prompted with the
theory, the claim and the question whether the claim is true, false or
unknown (uncertain for FOLIO), and the answer is the first label in the
generation. The reasoning prompt for ProofWriter asks the model to reason
step by step and to give the final answer on its own last line. GPQA-Diamond
uses the four-option mirror of the benchmark and asks the model to work
through the options briefly and end with "Answer: X". Because the answer
extractor of BIG-Bench Hard, a chain-of-thought few-shot task, reads a plain
continuation and matches nothing for any condition once the chat template is
applied to the shots, this one suite is run without
the template. The LongBench multi-hop datasets use the standard prompt and
report F1. On \branchproof{} the prompt follows the format of the training
documents, and the score is the fraction of items with a derivation accepted
by the checker and a correct answer. For \branchproof{} CoT the same held-out problems are given with
a reasoning prompt that does not name the training format, and the final answer of the first reply is scored
by exact match, averaged over chain lengths 5, 15 and 25. A random choice among the four candidates gives 25 percent,
and models without derivations in training lie below this value because they often name an atom that is not among the candidates or give no answer.

\paragraph{Benchmark subsets.} The chain subtasks of BIG-Bench Hard are web
of lies, tracking shuffled objects (three, five and seven objects), logical
deduction (three, five and seven objects) and formal fallacies. GPQA-Diamond
contains questions that require computing a quantity through several
dependent steps and questions that test recall of a concept, and only the
first kind involves a procedure of the kind the derivations contain. We
separate the two with a rule applied to the question text alone, so that
neither the gold answers nor the outputs of any model enter the split, and
anyone can recompute the subset from the public dataset. An item is
quantitative if its question, matched without regard to case, contains a
number followed by a unit,
\begin{alltt}\footnotesize
\textbackslash{}b\textbackslash{}d+(\textbackslash{}.\textbackslash{}d+)?\textbackslash{}s*(nm|mm|cm|km|kg|mol|ml|eV|keV|MeV|GeV|K|Hz|MHz|GHz
    |deg|\textdegree|%|pc|AU|M_|R_)
\end{alltt}
or contains a digit and matches
\begin{alltt}\footnotesize
\textbackslash{}b(what is the (value|ratio|factor|energy|wavelength|number|probability
    |concentration|pH|mass|radius|velocity|temperature)|calculate|compute
    |how many|by what factor|what fraction)\textbackslash{}b
\end{alltt}
where the line breaks are for display only. Under this rule, 73 of the 198
items fall into the quantitative subset and 125 into the remainder. For each
item, the sign test compares the pooled runs trained with derivations against
the pooled baseline runs. The quantitative items improve in 46 cases and
worsen in 19 ($p=0.001$, mean change $+4.9$ points), whereas the other items
improve in 48 and worsen in 42 ($p=0.60$, mean change $-0.2$ points).

\paragraph{Conventions in the tables.} Unless a table states otherwise, values are accuracy in percent and means over training seeds, \branchproof{} is reported at chain length 25, and \branchproof{} CoT averages chain lengths 5, 15 and 25. BIG-Bench Hard is averaged over subtasks in Tables~\ref{tab:main}, \ref{tab:share} and~\ref{tab:corpus} (over items for Tulu 3 at 25 percent) and over items in Tables~\ref{tab:ablations}, \ref{tab:general-ci} and~\ref{tab:ablations-full}, which gives a baseline of 64.9 against 65.0. The ProofWriter rows of Tables~\ref{tab:ablations}, \ref{tab:ablations-full} and~\ref{tab:fld} average depths 0 to 5, where at depth 0 the answer is stated in the theory, so their baselines differ from the depth-3 values of Table~\ref{tab:main}. For the Dolci mixture at 40 percent, the values of BIG-Bench Hard, its chain subtasks, GSM8K and HumanEval in the left block of Table~\ref{tab:share} and in Table~\ref{tab:corpus} come from the second evaluation of Table~\ref{tab:share}. An entry of $\pm$ 0.0 is a standard deviation below 0.05.

\paragraph{Overlap audit.} No evaluation item of ProofWriter, FOLIO or the
BIG-Bench Hard subtasks shares an eight-gram with any training derivation.

\section{Additional Results}
\subsection{General benchmarks}
\label{sec:general-table}

Table~\ref{tab:general} reports nine general benchmarks. GSM8K is five-shot
with a chain of thought, HumanEval and MBPP report pass@1 from a single
greedy sample, and MMLU, ARC-Challenge, LogiQA, HellaSwag, PIQA and
WinoGrande are scored by log-likelihood over the answer options with the
default prompts of the evaluation harness. The runs of the Qwen2.5-7B
baseline span 0.3 points on GSM8K, 0.1 on MMLU, 0.8 on ARC-Challenge, 0.6 on
LogiQA, 0.0 on HellaSwag, 0.4 on PIQA and 1.0 on WinoGrande. ARC-Challenge, HellaSwag and PIQA report length-normalised accuracy, and LogiQA is the version of Table~\ref{tab:breadth}. Table~\ref{tab:general-ci} in Appendix~\ref{sec:breadth} gives the gains as means and standard deviations over training seeds and is the reference for them.

\input{tab_general}

\subsection{BIG-Bench Hard by subtask}
\label{sec:bbh-table}

\input{tab_bbh}

\subsection{Web of lies by gold answer}
\label{sec:wol-table}

Table~\ref{tab:wol} breaks down web of lies by gold answer and by the number
of negating links, and Table~\ref{tab:steps} gives the intermediate value at
every position of the chain of thought. Web of lies has 250 items, 48.8 percent of which have the gold answer "yes", and a negating link is a person who says that the previous person lies. In its chain of thought the model writes one numbered line per person, so the truth value it writes at each position can be compared with the value the chain implies. Position 5 is the last person, so its value is the final answer up to answer extraction.

\input{tab_wol}
\input{tab_steps}

\subsection{FOLIO by gold label}
\label{sec:folio-table}

In the FOLIO evaluation set 35.5 percent of the items are true, and the baseline answers "true" on 51.7 percent (Table~\ref{tab:folio}).

\input{tab_folio}

\subsection{Multi-hop question answering}
\label{sec:multihop-table}

The three benchmarks of Table~\ref{tab:multihop} consist of supplied passages and a question whose answer requires two or three hops.

\input{tab_multihop}

\subsection{Derivations without instruction data}
\label{sec:alone-table}

Table~\ref{tab:alone} gives the ablation of Section~\ref{sec:ablations} that
removes the instruction data. Asked a benchmark question, these models emit the opening token of the derivation format and stop.

\input{tab_alone}

\subsection{Both renderings in one mixture}
\label{sec:mixed-table}

Table~\ref{tab:mixed} reports mixtures that contain both renderings of the same
derivations in two forms. The plain form interleaves the two renderings with
no marker of which one a given derivation uses, whereas the conditioned form prepends
to each training prompt one sentence that names the notation the derivation
will use, and we evaluate it with the same two sentences and with no sentence
at all. Both forms are trained at shares of 2, 5, 10 and 20 percent with Qwen2.5-7B on Dolci, as in
Table~\ref{tab:main}. The 5 and 10 percent \formal{} + \nat{} columns of Table~\ref{tab:main} are the conditioned rows of Table~\ref{tab:mixed}, the 1 and 25 percent columns come from separate runs, and \branchproof{} is scored there without the notation sentence.

The plain mixture at 10
percent gains 13.3 points on ProofWriter at inference depth 3, 9.8 points at
depth 5 and 5.3 points on FOLIO over the baseline, which is at the level of the
5 percent \formal{} mixture, while the plain mixtures at 2 and 5 percent gain
less and are not ordered by their share. At 20 percent the plain mixture gains
10.3 points at inference depth 3 and 1.8 points on FOLIO, below the 10 percent
mixture on both. At the matched share of 5 percent the conditioned mixture is
2.4 points above the plain one at inference depth 3 and 1.5 points below it on
FOLIO, at the matched share of 10 percent it is 4.0 points below it at
inference depth 3 and 2.0 points below it on FOLIO, and at the matched share of
20 percent it is 2.4 points below it at inference depth 3 and 0.5 points above
it on FOLIO, so transfer depends on the share more than on the conditioning.

With the notation instruction, the conditioned models write the notation that the
prompt asks for, and under either instruction their derivations are accepted by the checker at 96.5 to
100 percent in both renderings and at all four shares. When neither instruction is present,
they write almost no accepted derivation at 2 and 5 percent (20.0 and 15.0 percent),
whereas at 10 and 20 percent they write one at 99.0 and
100.0 percent. The model therefore needs the instruction to derive at all
at the two smaller shares, although it derives without it at the two larger ones.
The plain model at 2 percent writes an accepted derivation when it is
left to choose, and it also follows the formal instruction in form, with a
formal block in 100 percent of its answers at chain length 25, but
1.5 percent of those derivations are accepted by the checker. Training on both renderings without a
marker therefore leaves a model that can imitate the notation it is asked for
without being able to derive in it, and the one added sentence repairs this. The
failure is confined to the smallest share, since the plain mixtures at 5, 10 and
20 percent derive under the formal instruction at 96.5 percent and above.

\input{tab_mixed}

\subsection{ProofWriter by inference depth}
\label{sec:depth-figure}

\input{fig_depth}

\subsection{Log-likelihood scoring}
\label{sec:probe-table}

Table~\ref{tab:probe} uses the midtrained models of Appendix~\ref{sec:midtrain-detail} and the 1753 decidable items of the 2500 (856 true, 897 false). The pooled column mixes the two polarities, the next two columns rank within a polarity (852 negated, 901 positive items), and the last column is recorded to two digits.

\begin{table}[H]
\caption{AUC and probability of preferring "true" (\%) when decidable ProofWriter items are ranked by the log-likelihood margin between "true" and "false", for the midtrained models. Values in parentheses come from a second run.}
\label{tab:probe}
\begin{center}
\small
\begin{tabular}{lcccc}
\toprule
Mixture & AUC pooled & AUC negated & AUC positive & $P(\text{argmax}=\text{true})$ \\
\midrule
\ctrl{}    & $66.2$ ($65.4$) & $87.2$ ($86.9$) & $86.0$ ($85.8$) & $64.0$ ($63.0$) \\
\longdoc{} & $66.3$ ($66.4$) & $87.6$ ($87.7$) & $86.7$ ($86.7$) & $64.0$ ($64.0$) \\
\formal{}  & $71.1$ ($70.7$) & $88.9$ ($88.9$) & $86.8$ ($86.8$) & $55.0$ ($54.0$) \\
\nat{}     & $77.0$          & $89.8$          & $87.3$          & $48.0$ \\
\bottomrule
\end{tabular}
\end{center}
\end{table}

\paragraph{Correction for the answer prior.} To separate the gain from a
change of the preferred label, we score ProofWriter as multiple choice over
the three labels with 2{,}500 items (depths 0, 1, 2, 3 and 5, pooled, so the values differ from the per-depth means of Table~\ref{tab:ablations-full}) and divide each label's likelihood by the
model's mean likelihood of that label, estimated on the items of the other
depths. This correction raises the baseline from 40.4 to 46.0
percent, the formal mixture at 25 percent from 51.0 to 53.2 percent and the
English mixture at 10 percent from 50.3 to 52.5 percent, so both mixtures keep
a lead of 7.2 and 6.5 points. The AUC of the corrected scores rises from 62.0
for the baseline to 67.9 and 67.6. Among the content ablations of the formal
mixture, the shuffled derivations reach 54.7 percent (AUC 69.4), the
procedural traces 50.8 and the answers alone 48.1, and the untuned base model
reaches 42.5 percent. With the mean taken separately for negated claims
(those containing "not") and affirmative claims, the baseline reaches 48.8
percent, the formal and English mixtures 48.0 and 47.4, the content ablations
47.5 to 49.0 and the base model 37.6, so the lead of both mixtures disappears.
Since 785 of the 852 negated claims have the gold label false, this correction
gives every model the polarity cue and is therefore conservative. It concerns
only log-likelihood scoring on ProofWriter and excludes the generated answers of
Table~\ref{tab:main} and the gains on held-out generator problems and BBH. Because these scores come from the instruction-tuning mixtures of Table~\ref{tab:main} and those of Table~\ref{tab:probe} from midtrained models, the AUC values differ between the two.

\subsection{Perturbation tests}
\label{sec:perturbation}

Both tests use the midtrained models of Table~\ref{tab:probe}. In the first test we toggle the polarity of the claim and leave the theory
untouched, so a model that ignores negation answers both versions
identically. The baseline does so on 37.6 percent of the 1753 decidable items and the
length-matched baseline on 37.6 percent, against 28.5 percent for the formal
and 24.2 percent for the English mixture, with a second run within half a
point throughout. Every model answers the positive version of a negated and
false item correctly about 68 percent of the time, so the models separate on
the negated version alone.

In the second test we remove the premises that support the claim, which makes
the gold label unknown, and check whether the additional "false" answers
survive. Most do not, as expected of answers grounded in the
premises. On the 785 negated false items, the probability that the formal model answers "false" under log-likelihood scoring (recorded to two digits, not comparable with the generated answers of Table~\ref{tab:negsel})
falls from 53.0 to 27.0 percent once the supporting facts are gone, and the
baseline falls from 35.0 to 20.0 percent. The English model retains more, falling
from 67.0 to 46.0 percent, so about four fifths of its advantage on this cell
survives the removal of the evidence for it. The formal rendering therefore
gives a smaller gain that is more firmly tied to the premises, whereas the
English rendering gives a larger gain, part of which is a shifted default for
negated claims.

\begin{revblock}
\paragraph{Negated claims with the gold label unknown.} ProofWriter itself
contains 426 negated claims with the gold label unknown, where the positive
atom cannot be derived. Table~\ref{tab:negsel} gives the share of "false"
answers on negated claims by gold label. Every trained model answers
"false" more often on unknown as well as on false claims, so most of the
rise in accuracy on negated false claims comes with a general shift toward
"false" for negated claims. The gap between false and unknown claims, which
requires deciding whether the positive atom is derivable, grows from 6.6 to
16.5 (English) and 18.0 points (formal, 5\%), and at depths 1 to 5, where the atom is not stated in the
theory, from 0.7 to 8.6 and 10.7 points. Procedural and shuffled traces produce a
gap of the same size, so the growth of the gap does not depend on correct
derivations. Table~\ref{tab:negsel} counts 67 true, 785 false and 426 unknown negated items and includes the runs of Table~\ref{tab:mechanism}.

\begin{table}[H]
\caption{Share of "false" answers (\%) on negated ProofWriter claims by gold label, depths 0 to 5, direct answering. Gap is the false minus the unknown column.}
\label{tab:negsel}
\begin{center}
\small
\begin{tabular}{lccccc}
\toprule
Mixture & True & False & Unknown & Gap & Gap, depth $\geq 1$ \\
\midrule
\ctrl{} & 0.0 & 17.2 & 10.6 & 6.6 & 0.7 \\
\formal{} 5\% & 8.0 & 50.1 & 32.1 & 18.0 & 10.7 \\
\formal{} 25\% & 7.5 & 56.9 & 38.3 & 18.7 & 8.8 \\
\nat{} 10\% & 6.5 & 51.8 & 35.3 & 16.5 & 8.6 \\
\formal{} 25\%, procedural & 6.0 & 51.6 & 34.5 & 17.1 & 7.9 \\
\nat{} 10\%, procedural & 7.5 & 55.9 & 40.1 & 15.8 & 8.2 \\
\formal{} 25\%, shuffled & 10.4 & 66.6 & 46.9 & 19.7 & 9.5 \\
\nat{} 10\%, FLD & 1.5 & 31.0 & 15.6 & 15.4 & 8.1 \\
\bottomrule
\end{tabular}
\end{center}
\end{table}
\end{revblock}

\section{Qualitative Examples}
\label{sec:examples}

Each example below is an item that the Qwen2.5-7B baseline answers
incorrectly and that the models trained with 10 percent formal and 10
percent English derivations both answer correctly, all from the same run
of each condition. The
responses are reproduced verbatim apart from the omission of repeated
prefixes.

\paragraph{ProofWriter.} The theory is "The bear needs the dog. The cow is
kind. The cow is nice. The cow likes the dog. The cow needs the dog. The dog
chases the rabbit. The dog likes the bear. The dog likes the rabbit. The
rabbit chases the bear. The rabbit chases the cow. The rabbit is blue. The
rabbit is kind. The rabbit likes the cow. The rabbit needs the dog. If
someone needs the rabbit then the rabbit likes the bear. If someone needs the
rabbit and they chase the dog then they need the bear. If someone is kind
then they like the dog. If someone likes the bear and they are blue then
they chase the rabbit. If the rabbit likes the dog then the dog is kind. If
someone chases the dog then the dog likes the cow. If someone likes the dog
then they are round. If the rabbit likes the dog and the rabbit chases the
cow then the dog likes the cow. If someone needs the dog and the dog is kind
then the dog needs the rabbit." The claim is "The dog does not need the
rabbit", which is false, since the rabbit is kind, therefore likes the dog,
therefore the dog is kind, and the rabbit needs the dog, so the dog needs
the rabbit. The baseline answers "True" and both trained models answer
"False".

\paragraph{FOLIO.} The premises are "A Japanese game company created the
game the Legend of Zelda. All games on the Top 10 list are made by Japanese
game companies. If a game sells more than one million copies, then it will
be included in the Top 10 list. The Legend of Zelda sold more than one
million copies." The claim "The Legend of Zelda is not on the Top 10 list"
is false. The baseline answers "Uncertain" and both trained models answer
"False". A second item has the premises "Beethoven leads the Vienna Music
Society. Vienna Music Society is an orchestra. Orchestras are led by
conductors." and the claim "Beethoven is not a conductor". The baseline
answers "True" and both trained models answer "False".

\paragraph{Web of lies.} This item adds to the one in
Appendix~\ref{sec:moved}.

\begin{small}
\begin{quote}
\textbf{Question.} Jim lies. Yoland says Jim lies. Willian says Yoland tells
the truth. Delbert says Willian lies. Shalonda says Delbert tells the truth.
Does Shalonda tell the truth?

\textbf{Baseline.} (1) Jim lies. (2) Since Jim lies and Yoland says Jim lies,
Yoland tells the truth. (3) Willian tells the truth. (4) Since Willian tells
the truth and Delbert says Willian lies, Delbert lies. (5) Since we know from
(4) that Delbert \emph{tells the truth}, and Shalonda says Delbert tells the
truth, Shalonda tells the truth. So the answer is Yes.

\textbf{With derivations.} Steps (1) to (4) as above. (5) Since we know from
(4) that Delbert lies, and Shalonda says Delbert tells the truth, Shalonda
lies. So the answer is No.
\end{quote}
\end{small}

\paragraph{Tracking shuffled objects.} On an item with five holders and five swaps the
baseline reaches the correct final state and then selects the wrong option
letter, whereas the trained models do not.

\paragraph{GPQA-Diamond.} An uncharged spherical conductor of radius $R$
contains an off-centre cavity with a charge $+q$ inside, and the task is
to find the field at a point $P$ outside the conductor at distance $L$ from
the centre of the conductor and $l$ from the centre of the cavity. The
baseline writes that the field "is the same as if the charge were
concentrated at the center of the cavity" and answers $q/(4\pi\epsilon_0
l^2)$. The trained models write that the conductor shields the position of
the charge, so the field is that of a charge at the centre of the conductor,
and answer $q/(4\pi\epsilon_0 L^2)$.

\section{Verification of Derivations}
\label{sec:verification}

A derivation in the trained format is
checked by the same program that wrote the training data. On the generator's
own problems, an accepted derivation contains the correct answer in
99 percent of samples, so selecting the first accepted derivation out of
16 matches the accuracy of selecting with the gold answer. On
ProofWriter the checker agrees with the published label on 84 to 99 percent
of items depending on the depth, and an accepted derivation is correct
between 53 and 69 percent of the time, because for many items (about half at depth 1 and 17 percent at depth 3) the answer depends on
whether a claim is underivable, which a forward chain cannot show. The
coupling between validity and correctness therefore holds where the checker
is complete for the task, which makes the trained format a candidate for
verifier-based training on deduction \citep{lambert2025tulu, yue2025does},
although we do not pursue this here.

\section{Notation Crossover on the Generator}
\label{sec:crossover}

In an experiment on the generator problems alone, the ordering of the two
renderings in depth generalisation depends on the depth of the training
proofs. We fine-tune OLMo-3-7B with LoRA adapters on 50{,}000 paired
examples per condition, one condition per rendering, for 10{,}000 optimizer
steps, on generator data prepared for this experiment and separate from the instruction mixtures of the main text, and we evaluate at chain lengths beyond the longest one seen in
training with 16 samples per prompt and one greedy decode.
As Figure~\ref{fig:crossover} shows, English supervision
generalises further as long as the training proofs reach at most 20 hops, whereas at
25 hops the ordering reverses and formal supervision reaches $75.0\pm9.5$
percent out-of-distribution accuracy against $17.8\pm4.7$ percent for English
supervision. With sixteen samples the reversal moves to 15 hops, so formal
supervision first widens the set of problems the model can reach and only
later improves its first attempt.

\input{fig_crossover}

The crossover follows from the supervision alone, since the prompt, the
answer and the latent proof are identical in the two conditions at every
depth. It survives a baseline that equates the number of supervised target
tokens by subsampling the longer condition and a replication with a second run. Without a schema
marker that identifies the active branch on 80 percent of training examples, the ordering at 25 hops reverses
(out-of-distribution \passk{1} of $43.1\pm7.7$ percent for \formal{} and
$78.5\pm14.9$ for \nat{}), so the formal advantage there depends on this marker. Concatenating
both renderings into one target fails, with $0.5\pm0.4$ percent
out-of-distribution \passk{1}, whereas placing an output-mode tag on separate
examples reaches $50.3\pm6.4$ percent in formal mode.

\section{Midtraining}
\label{sec:midtrain-detail}

To add the same derivations during midtraining, we midtrained Qwen2.5-7B
on 2.5 billion tokens, 2{,}385 steps at sequence length 8{,}192 with a
global batch of 128 sequences, with a tenth of the loss tokens replaced by
72{,}000 generated documents packed without splitting, and then applied the
same instruction tuning to every condition. The conditions are the baseline,
a length-matched baseline that replaces the same tokens by ordinary long
documents (\longdoc{}), and the formal and English renderings, with one
midtraining run per condition. As Table~\ref{tab:midtrain} shows, midtraining
also produces the gain on ProofWriter, 12.6 points for
the English rendering at inference depth 3, which a second instruction-tuning
run reproduces to within 0.1 points, and the gain again lies in the items
with the gold label false. It also leaves the general benchmarks flat apart
from a loss of 2 to 3 points on LogiQA that the second run reproduces.
Midtraining is the more expensive route and gives no larger gain, $+12.6$ points at depth 3 for English over its own baseline (44.4 percent) against $+13.9$ for instruction tuning (baseline 39.3). The midtrained base models write checker-valid
derivations on every generator problem up to chain length 25 when prompted
in the format of their training documents, and the baseline base writes
none. Ordinary instruction tuning removes this ability, and the lower half
of Table~\ref{tab:midtrain} shows what remains of it, with the derivations
raising greedy accuracy on the generator's
problems by 12 to 48 points and \passk{16} by 14 to 39 points. The upper part of Table~\ref{tab:midtrain} uses 500 ProofWriter items per depth and gives, for the items pooled over depths 1 to 5, the accuracy by gold label, the two-class accuracy (the mean of the accuracies on gold-true and gold-false items) and the fraction of answers "true". The lower part uses 200 items per chain length, with greedy decoding and \passk{16} at temperature 0.8.

\begin{table}[H]
\caption{Midtraining on Qwen2.5-7B followed by instruction tuning without derivations, in \%. Upper part: ProofWriter. Lower part: held-out generator problems.}
\label{tab:midtrain}
\begin{center}
\small
\setlength{\tabcolsep}{4pt}
\begin{tabular}{lccccccccc}
\toprule
 & \multicolumn{5}{c}{ProofWriter by inference depth} & \multicolumn{4}{c}{pooled depths 1 to 5} \\
\cmidrule(lr){2-6}\cmidrule(lr){7-10}
Condition & 0 & 1 & 2 & 3 & 5 & answers true & gold true & gold false & two-class \\
\midrule
\ctrl{}     & 44.2 & 32.8 & 44.0 & 44.4 & 46.0 & 66.3 & 70.4 & 38.5 & 54.4 \\
\longdoc{}  & 45.8 & 32.2 & 44.4 & 45.4 & 44.0 & 65.9 & 69.5 & 38.6 & 54.0 \\
\formal{}   & 48.0 & 35.8 & 49.4 & 50.0 & 50.2 & 56.4 & 66.5 & 54.2 & 60.3 \\
\nat{}      & \textbf{48.8} & \textbf{38.8} & \textbf{56.2} & \textbf{57.0} & \textbf{56.4} & 49.5 & 68.3 & \textbf{68.0} & \textbf{68.2} \\
\midrule
 & & \multicolumn{5}{c}{generator problems by chain length} \\
\cmidrule(lr){3-7}
Decoding & Condition & 5 & 10 & 15 & 20 & 25 \\
\midrule
greedy & \ctrl{} & 5.0 & 3.5 & 11.0 & 9.0 & 6.5 \\
greedy & \longdoc{} & 7.5 & 11.0 & 12.0 & 15.0 & 12.0 \\
greedy & \formal{} & 31.5 & 17.5 & 27.5 & 21.5 & 19.5 \\
greedy & \nat{} & \textbf{52.5} & \textbf{34.5} & \textbf{30.5} & \textbf{24.5} & \textbf{29.5} \\
\passk{16} & \ctrl{} & 58.0 & 55.5 & 58.5 & 60.0 & 53.0 \\
\passk{16} & \longdoc{} & 63.0 & 63.5 & 61.0 & 63.5 & 56.0 \\
\passk{16} & \formal{} & \textbf{97.0} & 85.5 & 79.0 & 74.0 & 71.5 \\
\passk{16} & \nat{} & 95.5 & \textbf{91.5} & \textbf{84.5} & \textbf{78.0} & \textbf{82.5} \\
\bottomrule
\end{tabular}
\end{center}
\end{table}

%% file: alg_method.tex
\begin{algorithm}[t]
\caption{Replacement of a share $p$ of an instruction corpus with generated derivations.}
\label{alg:method}
\begin{algorithmic}[1]
\Require instruction corpus $\mathcal{C}$ with $N$ examples, share $p$, rendering $r$, maximum chain length $D_{\max}$
\State $\mathcal{M} \gets$ $(1-p)N$ examples sampled uniformly from $\mathcal{C}$
\For{$k = 1, \dots, pN$}
  \State sample $D \le D_{\max}$; build a chain of $D$ layers with fresh constants
  \State add distractor rules at every layer and a question over 4 candidates
  \State assert that the Horn closure derives exactly one candidate
  \State $\mathcal{M} \gets \mathcal{M} \cup \{(\text{prompt}, \textsc{Render}_r(\text{proof}))\}$
\EndFor
\State fine-tune the base model on $\mathcal{M}$ for one epoch
\State at evaluation, $\textsc{Check}$ accepts a derivation iff every line is licensed and it ends in the target atom
\end{algorithmic}
\end{algorithm}

%% file: tab_general.tex
\begin{table}[H]
\caption{General benchmarks for Qwen2.5-7B, in \%.}
\label{tab:general}
\begin{center}
\small
\setlength{\tabcolsep}{4.5pt}
\begin{tabular}{lccccccccc}
\toprule
 & & \multicolumn{4}{c}{\formal} & \multicolumn{4}{c}{\nat} \\
\cmidrule(lr){3-6}\cmidrule(lr){7-10}
Benchmark & Baseline & 1\% & 5\% & 10\% & 25\% & 1\% & 5\% & 10\% & 25\% \\
\midrule
GSM8K      & 77.0 & 76.5 & 76.7 & 76.2 & 76.8 & 76.5 & 75.7 & 76.4 & 78.2 \\
MMLU       & 70.3 & 70.2 & 69.7 & 70.0 & 69.5 & 70.2 & 70.2 & 70.3 & 69.9 \\
ARC-C      & 49.6 & 52.4 & 50.7 & 50.4 & 49.8 & 51.1 & 51.9 & 49.9 & 50.7 \\
LogiQA     & 36.8 & 38.0 & 36.8 & 38.9 & 38.4 & 37.5 & 36.6 & 38.5 & 37.6 \\
HellaSwag  & 73.2 & 73.4 & 73.2 & 73.2 & 73.6 & 73.3 & 73.6 & 73.5 & 73.5 \\
PIQA       & 80.5 & 81.0 & 80.8 & 80.9 & 80.7 & 80.6 & 81.0 & 80.8 & 80.5 \\
WinoGrande & 71.0 & 70.6 & 70.3 & 71.0 & 71.3 & 71.3 & 70.2 & 70.7 & 71.4 \\
HumanEval  & 66.8 & 67.1 & \rev{63.6} & 68.3 & \rev{62.8} & 65.9 & 63.4 & 69.5 & 65.2 \\
MBPP       & 65.2 & 64.8 & \rev{64.9} & 65.2 & \rev{65.2} & 65.2 & 64.6 & 64.8 & 66.4 \\
\bottomrule
\end{tabular}
\end{center}
\end{table}

%% file: tab_bbh.tex
\begin{table}[H]
\caption{BIG-Bench Hard by subtask, accuracy in \%. "Chain" pools the eight chain subtasks (Appendix~\ref{sec:metrics}) and "others" the remaining 19.}
\label{tab:bbh}
\begin{center}
\begin{tabular}{llcccc}
\toprule
Notation & Share & macro & chain (8) & others (19) & web of lies \\
\midrule
none    & 0\%  & $65.0$ & $62.2$ & $66.1$ & $85.5$ \\
formal  & 1\%  & $66.2$ & $66.1$ & $66.3$ & $92.7$ \\
formal  & 5\%  & $67.2$ & $67.6$ & $67.1$ & $95.9$ \\
formal  & 10\% & $\mathbf{67.7}$ & $\mathbf{68.9}$ & $67.2$ & $97.6$ \\
formal  & 25\% & $66.6$ & $67.5$ & $66.3$ & $\mathbf{98.1}$ \\
English & 1\%  & $65.3$ & $63.2$ & $66.1$ & $84.1$ \\
English & 5\%  & $66.6$ & $65.2$ & $67.2$ & $84.5$ \\
English & 10\% & $66.9$ & $66.4$ & $67.2$ & $87.5$ \\
English & 25\% & $66.6$ & $65.6$ & $67.0$ & $87.6$ \\
\bottomrule
\end{tabular}
\end{center}
\end{table}

%% file: tab_wol.tex
\begin{table}[H]
\caption{Web of lies by gold answer and number of negating links, accuracy in \%.}
\label{tab:wol}
\begin{center}
\begin{tabular}{llccccc}
\toprule
Notation & Share & $P(\text{answers yes})$ & gold yes & gold no & 3 negating links & accuracy \\
\midrule
none    & 0\%  & $56.7$ & $93.2$ & $78.1$ & $71.7$ & $85.5$ \\
formal  & 1\%  & $50.0$ & $93.7$ & $91.7$ & $88.8$ & $92.7$ \\
formal  & 5\%  & $48.4$ & $95.4$ & $96.4$ & $95.7$ & $95.9$ \\
formal  & 10\% & $48.5$ & $97.3$ & $\mathbf{97.9}$ & $\mathbf{97.3}$ & $\mathbf{97.6}$ \\
English & 1\%  & $56.9$ & $92.1$ & $76.6$ & $69.0$ & $84.1$ \\
English & 5\%  & $57.1$ & $92.6$ & $76.8$ & $69.0$ & $84.5$ \\
English & 10\% & $53.9$ & $92.3$ & $82.8$ & $77.5$ & $87.5$ \\
\bottomrule
\end{tabular}
\end{center}
\end{table}

%% file: tab_steps.tex
\begin{table}[H]
\caption{Intermediate truth values in web of lies by position in the chain of thought, and final accuracy when all intermediate values are correct or at least one is not.}
\label{tab:steps}
\begin{center}
\small
\begin{tabular}{llccccccc}
\toprule
 & & \multicolumn{4}{c}{value still correct at position} & all steps & \multicolumn{2}{c}{final answer} \\
\cmidrule(lr){3-6}\cmidrule(lr){8-9}
Notation & Share & 2 & 3 & 4 & 5 & correct & steps ok & steps wrong \\
\midrule
none    & 0\%  & $100.0$ & $98.1$ & $92.1$ & $85.5$ & $84.9$ & $100.0$ & $3.5$ \\
formal  & 1\%  & $100.0$ & $98.7$ & $95.2$ & $92.8$ & $92.4$ & $99.9$ & $5.3$ \\
formal  & 5\%  & $100.0$ & $98.7$ & $96.5$ & $95.9$ & $95.5$ & $100.0$ & $8.8$ \\
formal  & 10\% & $100.0$ & $99.3$ & $97.7$ & $\mathbf{97.6}$ & $\mathbf{97.5}$ & $100.0$ & $5.3$ \\
English & 1\%  & $100.0$ & $97.9$ & $91.9$ & $84.1$ & $83.6$ & $100.0$ & $3.3$ \\
English & 5\%  & $100.0$ & $97.3$ & $91.9$ & $84.5$ & $84.1$ & $100.0$ & $2.5$ \\
English & 10\% & $100.0$ & $98.4$ & $93.2$ & $87.5$ & $87.1$ & $100.0$ & $3.1$ \\
\bottomrule
\end{tabular}
\end{center}
\end{table}

%% file: tab_folio.tex
\begin{table}[H]
\caption{FOLIO by gold label, accuracy in \%.}
\label{tab:folio}
\begin{center}
\begin{tabular}{llcccc}
\toprule
Notation & Share & false & true & uncertain & overall \\
\midrule
none    & 0\%  & $32.3$ & $80.1$ & $38.6$ & $51.4$ \\
formal  & 1\%  & $32.3$ & $80.6$ & $43.0$ & $53.0$ \\
formal  & 5\%  & $\mathbf{45.2}$ & $80.1$ & $45.9$ & $\mathbf{57.8}$ \\
formal  & 10\% & $37.1$ & $79.2$ & $\mathbf{52.2}$ & $57.1$ \\
English & 1\%  & $32.3$ & $83.8$ & $42.5$ & $54.0$ \\
English & 5\%  & $44.1$ & $78.7$ & $43.5$ & $56.2$ \\
English & 10\% & $42.5$ & $75.5$ & $44.9$ & $55.0$ \\
\bottomrule
\end{tabular}
\end{center}
\end{table}

%% file: tab_multihop.tex
\begin{table}[H]
\caption{Multi-hop question answering, F1 in \%.}
\label{tab:multihop}
\begin{center}
\begin{tabular}{llccc}
\toprule
Notation & Share & HotpotQA & 2WikiMultihopQA & MuSiQue \\
\midrule
none    & 0\%  & $55.5$ & $39.7$ & $31.1$ \\
formal  & 1\%  & $54.6$ & $39.7$ & $31.3$ \\
formal  & 5\%  & $56.1$ & $41.3$ & $32.7$ \\
formal  & 10\% & $54.8$ & $41.3$ & $31.0$ \\
formal  & 25\% & $55.2$ & $40.3$ & $31.6$ \\
English & 1\%  & $55.4$ & $40.0$ & $32.2$ \\
English & 5\%  & $55.4$ & $41.2$ & $\mathbf{34.2}$ \\
English & 10\% & $\mathbf{56.6}$ & $\mathbf{41.6}$ & $32.8$ \\
\midrule
\multicolumn{2}{l}{range over baseline runs} & $0.1$ & $1.1$ & $1.5$ \\
\bottomrule
\end{tabular}
\end{center}
\end{table}

%% file: tab_alone.tex
\begin{table}[H]
\caption{Training on derivations without instruction data.}
\label{tab:alone}
\begin{center}
\small
\begin{tabular}{lcccc}
\toprule
training data & \branchproof{} & PW d3 & PW d5 & FOLIO \\
\midrule
instruction data only & $0.3$ & $39.3$ & $41.2$ & $51.4$ \\
5 percent \formal{} in instruction data & $99.3$ & $50.0$ & $48.9$ & $57.8$ \\
\formal{} derivations only & $100.0$ & $0.0$ & $0.0$ & $0.0$ \\
\nat{} derivations only & $100.0$ & $0.0$ & $0.0$ & $0.0$ \\
\bottomrule
\end{tabular}
\end{center}
\end{table}

%% file: tab_mixed.tex
\begin{table}[t]
\caption{Mixtures with both renderings of the same derivations, with and without a notation sentence in training, in \%. \branchproof{} is given under prompts that ask for no notation, the formal or the English one.}
\label{tab:mixed}
\begin{center}
\footnotesize
\begin{tabular}{lcccccc}
\toprule
 & \multicolumn{3}{c}{\branchproof{} by prompt} & & & \\
\cmidrule(lr){2-4}
Mixture & none & formal & English & PW d3 & PW d5 & FOLIO \\
\midrule
baseline                        & $0.3$  & --     & --      & $39.3$ & $41.2$ & $51.4$ \\
5\% \formal{}                  & $99.3$ & --     & --      & $50.0$ & $48.9$ & $57.8$ \\
\midrule
2\% both renderings            & $92.5$ & $1.5$  & $99.0$  & $47.0$ & $47.0$ & $51.2$ \\
5\% both renderings            & $95.0$ & $96.5$ & $100.0$ & $40.8$ & $42.2$ & $54.2$ \\
10\% both renderings           & $99.5$ & $98.5$ & $99.5$  & $52.6$ & $51.0$ & $56.7$ \\
20\% both renderings           & $100.0$ & $99.0$ & $100.0$ & $49.6$ & $49.4$ & $53.2$ \\
2\% both, conditioned          & $20.0$ & $97.0$ & $99.5$  & $47.0$ & $46.8$ & $50.7$ \\
5\% both, conditioned          & $15.0$ & $96.5$ & $100.0$ & $43.2$ & $43.6$ & $52.7$ \\
10\% both, conditioned         & $99.0$ & $98.0$ & $99.0$  & $48.6$ & $44.8$ & $54.7$ \\
20\% both, conditioned         & $100.0$ & $100.0$ & $100.0$ & $47.2$ & $47.4$ & $53.7$ \\
\bottomrule
\end{tabular}
\end{center}
\end{table}

%% file: fig_depth.tex
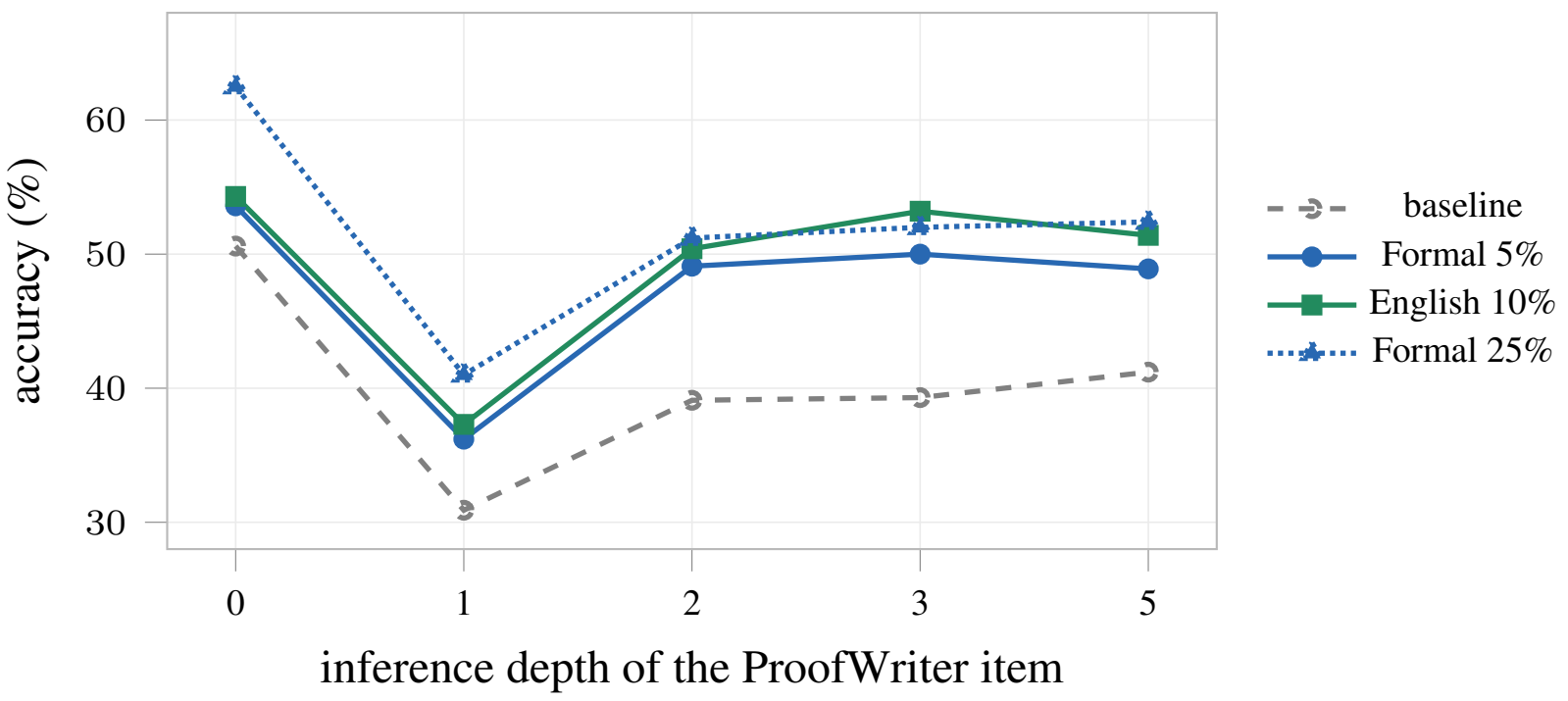
\begin{figure}[H]
\centering
\begin{tikzpicture}
\begin{axis}[
  width=0.62\linewidth, height=5.2cm,
  xmin=-0.3, xmax=4.3, ymin=28, ymax=68,
  xtick={0,1,2,3,4}, xticklabels={0,1,2,3,5},
  ytick={30,40,50,60},
  tick align=outside, tick pos=left,
  xlabel={inference depth of the ProofWriter item},
  ylabel={accuracy (\%)},
  grid=major, grid style={gray!16, line width=0.3pt},
  axis line style={gray!55},
  label style={font=\footnotesize}, tick label style={font=\scriptsize},
  legend style={at={(1.03,0.5)}, anchor=west, draw=none, fill=none,
                font=\scriptsize, row sep=-1pt},
  every axis plot/.append style={line width=1.0pt},
]
  \addplot [gray, mark=o, mark size=1.5pt, dashed] coordinates {(0,50.6) (1,30.9) (2,39.1) (3,39.3) (4,41.2)};
  \addplot [formalcol, mark=*, mark size=1.5pt] coordinates {(0,53.6) (1,36.2) (2,49.1) (3,50.0) (4,48.9)};
  \addplot [natcol, mark=square*, mark size=1.5pt] coordinates {(0,54.3) (1,37.3) (2,50.4) (3,53.2) (4,51.4)};
  \addplot [formalcol, mark=triangle*, mark size=2pt, densely dotted] coordinates {(0,62.5) (1,41.0) (2,51.2) (3,52.0) (4,52.4)};
  \legend{baseline, Formal 5\%, English 10\%, Formal 25\%}
\end{axis}
\end{tikzpicture}
\caption{Accuracy on ProofWriter for Qwen2.5-7B by the inference depth of
the item, in percent.}
\label{fig:depth}
\end{figure}

%% file: fig_crossover.tex
\pgfplotsset{crossoverstyle/.style={
    width=0.34\linewidth, height=4.5cm,
    xmin=4, xmax=26, ymin=0, ymax=105,
    xtick={5,10,15,20,25}, ytick={0,25,50,75,100},
    tick align=outside, tick pos=left,
    xlabel={maximum training depth},
    grid=major, grid style={gray!16, line width=0.3pt},
    axis line style={gray!55},
    label style={font=\footnotesize}, tick label style={font=\scriptsize},
    title style={font=\small, yshift=-2pt},
    every axis plot/.append style={line width=1.0pt},
}}
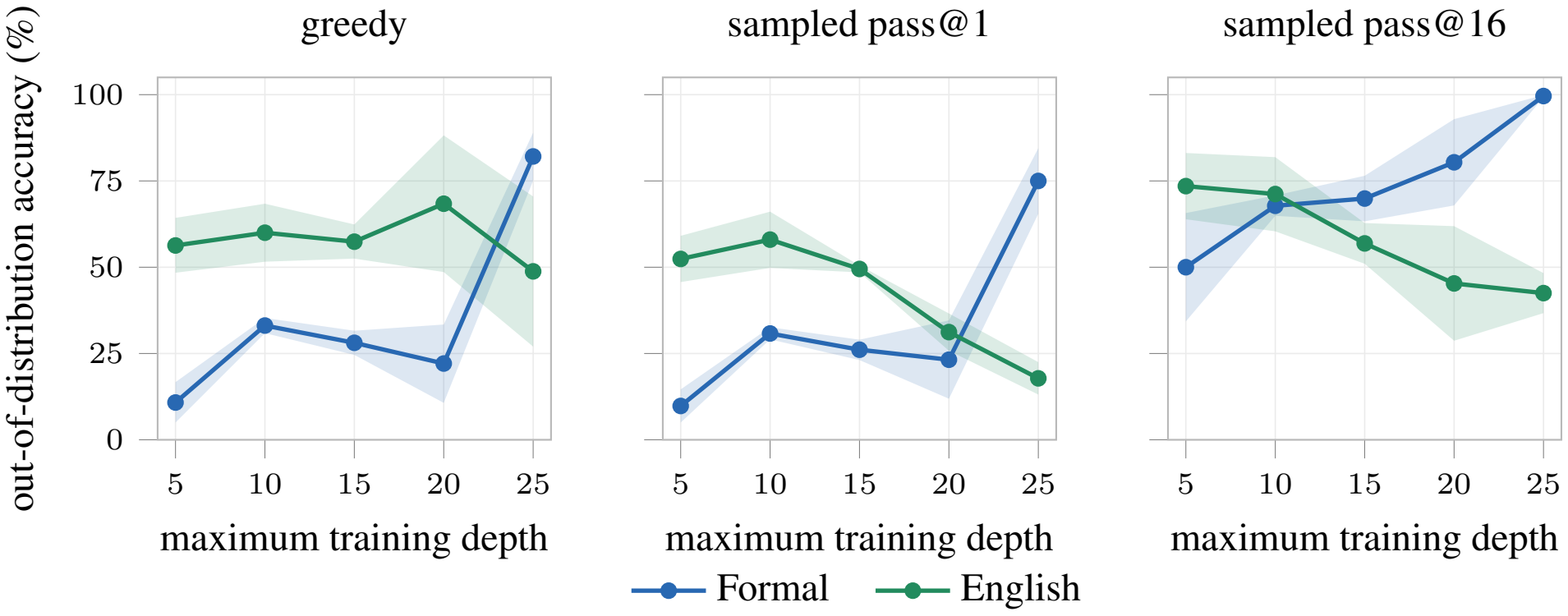
\begin{figure}[H]
\centering
\begin{tikzpicture}
\begin{axis}[crossoverstyle, name=plot1,  title={greedy}, ylabel={out-of-distribution accuracy (\%)},]
  \addplot [name path=logicu, draw=none, forget plot] coordinates {(5,16.7) (10,35.3) (15,31.6) (20,33.4) (25,89.0)};
  \addplot [name path=logicl, draw=none, forget plot] coordinates {(5,5.0) (10,30.9) (15,24.6) (20,10.7) (25,75.1)};
  \addplot [formalcol, opacity=0.16, forget plot] fill between [of=logicu and logicl];
  \addplot [name path=nlu, draw=none, forget plot] coordinates {(5,64.3) (10,68.4) (15,62.4) (20,88.2) (25,70.5)};
  \addplot [name path=nll, draw=none, forget plot] coordinates {(5,48.4) (10,51.6) (15,52.5) (20,48.6) (25,27.0)};
  \addplot [natcol, opacity=0.16, forget plot] fill between [of=nlu and nll];
  \addplot [formalcol, mark=*, mark size=1.4pt] coordinates {(5,10.8) (10,33.1) (15,28.1) (20,22.1) (25,82.1)};
  \addplot [natcol, mark=*, mark size=1.4pt] coordinates {(5,56.3) (10,60.0) (15,57.4) (20,68.4) (25,48.8)};
\end{axis}
\begin{axis}[crossoverstyle, name=plot2, legend style={at={(0.5,-0.32)}, anchor=north, legend columns=2, draw=none, fill=none, font=\footnotesize, /tikz/every even column/.append style={column sep=8pt}}, at={($(plot1.east)+(0.9cm,0)$)}, anchor=west, title={sampled \passk{1}}, yticklabels={},]
  \addplot [name path=logicu, draw=none, forget plot] coordinates {(5,14.6) (10,32.6) (15,29.0) (20,34.6) (25,84.5)};
  \addplot [name path=logicl, draw=none, forget plot] coordinates {(5,5.0) (10,29.1) (15,23.1) (20,11.9) (25,65.5)};
  \addplot [formalcol, opacity=0.16, forget plot] fill between [of=logicu and logicl];
  \addplot [name path=nlu, draw=none, forget plot] coordinates {(5,59.1) (10,66.1) (15,50.5) (20,36.6) (25,22.5)};
  \addplot [name path=nll, draw=none, forget plot] coordinates {(5,45.7) (10,49.8) (15,48.5) (20,25.8) (25,13.1)};
  \addplot [natcol, opacity=0.16, forget plot] fill between [of=nlu and nll];
  \addplot [formalcol, mark=*, mark size=1.4pt] coordinates {(5,9.8) (10,30.8) (15,26.1) (20,23.2) (25,75.0)};
  \addplot [natcol, mark=*, mark size=1.4pt] coordinates {(5,52.4) (10,58.0) (15,49.5) (20,31.2) (25,17.8)};
  \legend{Formal, English}
\end{axis}
\begin{axis}[crossoverstyle, name=plot3, at={($(plot2.east)+(0.9cm,0)$)}, anchor=west, title={sampled \passk{16}}, yticklabels={},]
  \addplot [name path=logicu, draw=none, forget plot] coordinates {(5,65.7) (10,70.8) (15,76.5) (20,92.9) (25,99.9)};
  \addplot [name path=logicl, draw=none, forget plot] coordinates {(5,34.3) (10,64.9) (15,63.3) (20,67.9) (25,99.3)};
  \addplot [formalcol, opacity=0.16, forget plot] fill between [of=logicu and logicl];
  \addplot [name path=nlu, draw=none, forget plot] coordinates {(5,83.1) (10,81.9) (15,62.8) (20,61.9) (25,48.3)};
  \addplot [name path=nll, draw=none, forget plot] coordinates {(5,63.9) (10,60.4) (15,51.0) (20,28.7) (25,36.7)};
  \addplot [natcol, opacity=0.16, forget plot] fill between [of=nlu and nll];
  \addplot [formalcol, mark=*, mark size=1.4pt] coordinates {(5,50.0) (10,67.8) (15,69.9) (20,80.4) (25,99.6)};
  \addplot [natcol, mark=*, mark size=1.4pt] coordinates {(5,73.5) (10,71.2) (15,56.9) (20,45.3) (25,42.5)};
\end{axis}
\end{tikzpicture}
\caption{Out-of-distribution answer accuracy on \branchproof{} against maximum
training depth, for three decoding rules. Shaded regions give one standard
deviation. With greedy decoding and \passk{1} the crossover lies
at maximum training depth 25, whereas with sixteen sampled draws it lies at 15, ten
depth levels earlier.}
\label{fig:crossover}
\end{figure}

%% file: appendix_moved.tex
\section{Further results on Qwen2.5-7B and Qwen2.5-32B}
\label{sec:moved}

\paragraph{Size of the instruction mixture.}
Table~\ref{tab:size} varies the size of the instruction-tuning dataset
between 25{,}000 and 200{,}000 examples. The average accuracy of the baseline
drops by about 2 points from 100{,}000 examples on, mostly on ProofWriter,
while the average of the mixtures with derivations varies by less than 2 points
across all sizes. Replacing 5 or 10 percent of the examples therefore raises
the average at every size, and most with 100{,}000 examples. With 10 percent,
web of lies and 2WikiMQA improve at every size, and MuSiQue improves in the two
larger mixtures, while FOLIO, BIG-Bench Hard and GPQA-Diamond move in both
directions. The gain does not grow with the absolute number of derivations,
since the same 5{,}000 derivations raise the average by less in the mixture of
50{,}000 examples than in the mixture of 100{,}000. Nearly every derivation is accepted
by the checker at every size. The number of derivations grows with the size of the mixture, from 1{,}250 to 20{,}000.

\input{tab_size}

\paragraph{Qwen2.5-32B.}
Table~\ref{tab:qwen32b} gives results of both renderings on
Qwen2.5-32B. The 32B baseline is at the ceiling on object tracking and web of
lies, and the gain at depth 3 is about a third of the gain on
Qwen2.5-7B. An earlier run of the formal rendering had shown a gain of
2.6 points on GPQA-Diamond, which the repeated runs do not reproduce.

\input{tab_qwen32b}

\paragraph{Shuffled lines in midtraining.}
In Table~\ref{tab:shuffle}, the derivations enter midtraining at a 10
percent share (Appendix~\ref{sec:midtrain-detail}) and are compared with a
length-matched baseline that replaces the same share by ordinary long
documents. On ProofWriter at inference depth 3 the ordered English derivations
improve accuracy by 12.6 points over the baseline and the shuffled ones, which permute the lines of each derivation, by 7.8,
against 1.0 for the length-matched baseline. On FOLIO the ordered derivations
gain 4.4 points in English and 5.4 in the formal rendering against 1.5 for the
shuffled ones, which yield no accepted derivation. In midtraining the tokens
alone thus account for most of the ProofWriter gain and the order for most of
the FOLIO gain.

\input{tab_shuffle}

\paragraph{Training depth.}
Table~\ref{tab:depth} gives the fraction of accepted derivations by chain
length for models trained on proofs of different depths.

\input{tab_depth2}

\paragraph{Example web of lies item.}
The following item shows the failure counted in Figure~\ref{fig:steps}.

\begin{small}
\begin{quote}
\textbf{Question.} Vina tells the truth. Helene says Vina lies. Kandi says
Helene tells the truth. Jamey says Kandi lies. Ka says Jamey lies. Does Ka
tell the truth?

\textbf{Baseline.} (1) Vina tells the truth. (2) Since Vina tells the truth
and Helene says Vina lies, Helene lies. (3) Since we know from (2) that
Helene \emph{tells the truth}, and Kandi says Helene tells the truth, Kandi
tells the truth. (4) Jamey lies. (5) Ka tells the truth. So the answer is
Yes.

\textbf{With 10 percent formal derivations.} (1) Vina tells the truth. (2)
Helene lies. (3) Since we know from (2) that Helene lies, and Kandi says
Helene tells the truth, Kandi lies. (4) Jamey tells the truth. (5) Ka lies.
So the answer is No.
\end{quote}
\end{small}

The baseline reads the opposite of its own step 2 at step 3.

%% file: tab_size.tex
\begin{table}[t]
\caption{Accuracy in \% of Qwen2.5-7B by size of the instruction mixture, with none (Base), 5\% or 10\% of the examples replaced by English derivations.}
\label{tab:size}
\begin{center}
\footnotesize
\setlength{\tabcolsep}{3pt}
\begin{tabular}{lcccccccccccc}
\toprule
 & \multicolumn{3}{c}{25k} & \multicolumn{3}{c}{50k} & \multicolumn{3}{c}{100k} & \multicolumn{3}{c}{200k} \\
\cmidrule(lr){2-4}\cmidrule(lr){5-7}\cmidrule(lr){8-10}\cmidrule(lr){11-13}
Benchmark & Base & 5\% & 10\% & Base & 5\% & 10\% & Base & 5\% & 10\% & Base & 5\% & 10\% \\
\midrule
PW d3        & 49.4 & 49.6 & \textbf{50.2} & 47.0 & \textbf{53.2} & 52.8 & 39.3 & 48.3 & \textbf{53.2} & 39.6 & 45.6 & \textbf{46.0} \\
PW d5        & 52.0 & \textbf{53.0} & 51.0 & 48.8 & \textbf{53.8} & 51.0 & 41.2 & 46.2 & \textbf{51.4} & 42.4 & 45.6 & \textbf{47.0} \\
FOLIO        & 52.2 & \textbf{54.2} & 53.2 & 52.2 & 52.2 & 52.2 & 51.4 & \textbf{56.2} & 55.0 & 54.2 & 52.2 & \textbf{54.7} \\
BBH          & 66.6 & \textbf{67.4} & 62.1 & 65.8 & 66.0 & \textbf{66.7} & 65.0 & 66.6 & \textbf{66.9} & 66.0 & \textbf{66.6} & 65.7 \\
Web of lies  & 86.0 & \textbf{91.2} & 90.8 & 85.2 & 85.2 & \textbf{89.2} & 85.5 & 84.5 & \textbf{87.5} & 86.4 & \textbf{88.8} & 86.8 \\
GPQA-Diamond & 32.8 & 34.8 & \textbf{38.4} & 35.9 & 35.9 & 34.8 & 31.8 & \textbf{35.4} & 34.0 & 32.8 & 32.8 & \textbf{33.3} \\
2WikiMQA     & 36.6 & 35.8 & \textbf{38.0} & 38.4 & 37.8 & \textbf{40.6} & 39.7 & 41.2 & \textbf{41.6} & 41.1 & 41.6 & \textbf{42.6} \\
MuSiQue      & 29.1 & \textbf{29.7} & 28.9 & \textbf{30.7} & 29.2 & 28.7 & 31.1 & \textbf{34.2} & 32.8 & 30.6 & \textbf{34.9} & 33.4 \\
\midrule
\textbf{Average} & 50.6 & \textbf{52.0} & 51.6 & 50.5 & 51.7 & \textbf{52.0} & 48.1 & 51.6 & \textbf{52.8} & 49.1 & 51.0 & \textbf{51.2} \\
\midrule\midrule
\branchproof{} & 0.0 & 99.0 & \textbf{100.0} & 0.0 & 99.0 & \textbf{100.0} & 0.3 & 99.7 & \textbf{100.0} & 0.0 & 100.0 & 100.0 \\
\bottomrule
\end{tabular}
\end{center}
\vspace{-8pt}
\end{table}

%% file: tab_qwen32b.tex
\begin{table}[t]
\caption{Qwen2.5-32B, accuracy in \%, mean $\pm$ standard deviation over training seeds.}
\label{tab:qwen32b}
\centering
\scriptsize
\setlength{\tabcolsep}{2pt}
\begin{tabular}{lccc}
\toprule
 & Baseline & \formal{} 5\% & \nat{} 10\% \\
\midrule
PW d1 & $\mathbf{48.2} \pm 3.3$ & $46.4 \pm 1.2$ & $44.8 \pm 2.8$ \\
PW d3 & $33.6 \pm 1.3$ & $37.2 \pm 1.2$ & $\mathbf{38.3} \pm 0.7$ \\
PW d5 & $27.5 \pm 3.0$ & $31.3 \pm 3.1$ & $\mathbf{34.4} \pm 2.1$ \\
PW CoT, d0--5 & $51.6 \pm 4.1$ & $\mathbf{55.4} \pm 1.4$ & $48.6 \pm 1.6$ \\
\branchproof{} CoT & $30.4 \pm 8.9$ & $\mathbf{97.6} \pm 1.1$ & $97.2 \pm 2.6$ \\
FOLIO & $63.7 \pm 1.2$ & $62.6 \pm 0.5$ & $\mathbf{63.9} \pm 0.3$ \\
BBH & $83.8 \pm 0.8$ & $82.4 \pm 1.6$ & $\mathbf{84.1} \pm 0.4$ \\
BBH tracking & $\mathbf{99.6} \pm 0.0$ & $99.4 \pm 0.1$ & $\mathbf{99.6} \pm 0.1$ \\
Web of lies & $100.0 \pm 0.0$ & $100.0 \pm 0.0$ & $100.0 \pm 0.0$ \\
GPQA-Diamond & $\mathbf{42.4} \pm 4.5$ & $40.7 \pm 1.2$ & $34.2 \pm 4.5$ \\
GSM8K & $88.3 \pm 1.3$ & $89.4 \pm 1.2$ & $\mathbf{89.6} \pm 0.2$ \\
MMLU & $\mathbf{81.4} \pm 0.1$ & $\mathbf{81.4} \pm 0.2$ & $81.1 \pm 0.2$ \\
IFEval & $\mathbf{44.2} \pm 3.7$ & $39.9 \pm 0.3$ & $41.3 \pm 1.9$ \\
\bottomrule
\end{tabular}
\end{table}

%% file: tab_shuffle.tex
\begin{table}[H]
\caption{Midtraining with derivations in 10\% of the tokens, followed by the same instruction tuning, accuracy in \%.}
\label{tab:shuffle}
\begin{center}
\small
\begin{tabular}{lccccc}
\toprule
 & \multicolumn{4}{c}{ProofWriter by inference depth} & \\
\cmidrule(lr){2-5}
midtraining condition & 1 & 2 & 3 & 5 & FOLIO \\
\midrule
baseline                       & $32.8$ & $44.0$ & $44.4$ & $46.0$ & $55.2$ \\
length-matched documents      & $32.2$ & $44.4$ & $45.4$ & $44.0$ & $56.2$ \\
formal derivations            & $35.8$ & $49.4$ & $50.0$ & $50.2$ & $\mathbf{60.6}$ \\
English derivations           & $\mathbf{38.8}$ & $\mathbf{56.2}$ & $\mathbf{57.0}$ & $\mathbf{56.4}$ & $59.6$ \\
English derivations, shuffled & $36.4$ & $50.6$ & $52.2$ & $53.2$ & $56.7$ \\
\bottomrule
\end{tabular}
\end{center}
\end{table}

%% file: tab_depth2.tex
\begin{table}[H]
\caption{Accepted derivations in \% of held-out problems by chain length, for models trained up to different chain lengths.}
\label{tab:depth}
\begin{center}
\small
\begin{tabular}{llccc}
\toprule
training band & notation & chain 5 & chain 15 & chain 25 \\
\midrule
5  & formal  & $99.8$ & $13.3$ & $11.8$ \\
5  & English & $100.0$ & $85.5$ & $55.0$ \\
15 & formal  & $100.0$ & $100.0$ & $45.0$ \\
15 & English & $100.0$ & $99.8$ & $\mathbf{99.5}$ \\
25 & formal  & $99.8$ & $100.0$ & $99.3$ \\
\bottomrule
\end{tabular}
\end{center}
\end{table}

%% file: appendix_extra.tex
\begin{revblock}
\section{Variation over training seeds}
\label{sec:seed-ci}

Table~\ref{tab:seed-ci} gives the baseline accuracy of Qwen2.5-7B on the main
benchmarks and the gain of each mixture over it. The baseline column is the
mean over training seeds with the standard deviation over seeds. For each
mixture we subtract the baseline mean from the accuracy of every seed and
report the mean and the standard deviation of these differences. Gains stated in the text are computed before rounding. These standard deviations exclude the variance of the baseline mean, and the standard error of a gain that includes it is $\sqrt{s_b^2/3+s_m^2/3}$ for baseline and mixture standard deviations $s_b$ and $s_m$, for example 1.2 points for GPQA-Diamond with the formal rendering at 25 percent. The baseline, the formal mixtures and the English mixtures up to 10 percent have three training runs. The English mixture at 25 percent, the combined mixture, the further model families of Table~\ref{tab:family}, and for the formal mixture at 25 percent the accuracies by gold label and claim polarity and the \branchproof{}, GPQA-quant and multi-hop values come from one run. The formal mixtures at 30, 40 and 50 percent and the mixtures and baselines of Table~\ref{tab:corpus} have repeated runs. For \branchproof{} CoT the generations of one run each are missing for the Dolci reasoning ablation at both shares, for the answers alone at 10 percent and for Qwen2.5-Math-7B, so these entries are means over the remaining runs.
Table~\ref{tab:balanced} reports balanced accuracy, macro-F1 and the recall of
each label on ProofWriter depth 3, and Table~\ref{tab:recall} the recall of
each label on FOLIO. The gold labels of ProofWriter depth 3 are 43 percent false, 40 percent true and 17 percent unknown.

\begin{table}[H]
\caption{Gain over the baseline in points for Qwen2.5-7B and baseline accuracy, mean $\pm$ standard deviation over training seeds.}
\label{tab:seed-ci}
\begin{center}
\footnotesize
\begin{tabular}{lccccc}
\toprule
Benchmark & Baseline & \formal{} 5\% & \formal{} 25\% & \nat{} 10\% & \nat{} 25\% \\
\midrule
ProofWriter d1 & 30.9 $\pm$ 0.3 & +5.3 $\pm$ 0.3 & +10.1 $\pm$ 1.4 & +6.3 $\pm$ 0.5 & +9.1 \\
ProofWriter d2 & 39.1 $\pm$ 0.3 & +10.0 $\pm$ 0.6 & +12.1 $\pm$ 0.2 & +11.3 $\pm$ 0.5 & +10.7 \\
ProofWriter d3 & 39.3 $\pm$ 0.8 & +10.7 $\pm$ 0.6 & +12.7 $\pm$ 0.3 & +13.9 $\pm$ 1.2 & +12.1 \\
ProofWriter d5 & 41.2 $\pm$ 0.6 & +7.7 $\pm$ 1.0 & +11.2 $\pm$ 2.3 & +10.2 $\pm$ 0.7 & +8.0 \\
ProofWriter d3 CoT & 39.9 $\pm$ 1.2 & +5.5 $\pm$ 0.7 & +14.3 $\pm$ 2.9 & +3.9 $\pm$ 4.5 & +7.1 \\
FOLIO & 51.4 $\pm$ 0.6 & +6.4 $\pm$ 1.0 & +4.3 $\pm$ 0.5 & +3.6 $\pm$ 0.8 & +2.3 \\
GPQA-Diamond & 31.8 $\pm$ 1.8 & +2.0 $\pm$ 3.0 & +4.0 $\pm$ 0.9 & +2.2 $\pm$ 1.1 & +0.0 \\
BIG-Bench Hard & 65.0 $\pm$ 0.5 & +2.2 $\pm$ 0.3 & +1.7 $\pm$ 0.2 & +2.0 $\pm$ 0.1 & +1.6 \\
BBH-chain & 62.2 $\pm$ 1.3 & +5.4 $\pm$ 0.9 & +5.3 $\pm$ 0.3 & +4.2 $\pm$ 0.3 & +3.4 \\
Web of lies & 85.5 $\pm$ 0.2 & +10.4 $\pm$ 0.5 & +12.7 $\pm$ 0.2 & +2.0 $\pm$ 1.2 & +2.1 \\
\bottomrule
\end{tabular}
\end{center}
\end{table}

\begin{table}[H]
\caption{ProofWriter depth 3: accuracy, balanced accuracy, macro-F1 and recall of each gold label in \%, means over training seeds.}
\label{tab:balanced}
\begin{center}
\footnotesize
\begin{tabular}{lcccccc}
\toprule
Model & Accuracy & Balanced acc. & Macro-F1 & Recall false & Recall true & Recall unknown \\
\midrule
Baseline & 39.3 & 33.5 & 29.8 & 21 & 73 & 6 \\
\formal{} 5\% & 50.0 & 41.2 & 39.0 & 54 & 66 & 3 \\
\formal{} 25\% & 51.6 & 43.1 & 42.1 & 56 & 66 & 7 \\
\nat{} 10\% & 53.2 & 43.9 & 41.6 & 56 & 72 & 4 \\
\nat{} 25\% & 51.4 & 43.0 & 41.8 & 52 & 70 & 7 \\
\bottomrule
\end{tabular}
\end{center}
\end{table}

\begin{table}[H]
\caption{FOLIO: accuracy, balanced accuracy and recall of each gold label in \%, means over training seeds.}
\label{tab:recall}
\begin{center}
\footnotesize
\begin{tabular}{lccccc}
\toprule
Model & Accuracy & Balanced acc. & Recall false & Recall true & Recall uncertain \\
\midrule
Baseline & 51.4 & 50.3 & 32 & 80 & 39 \\
\formal{} 5\% & 57.8 & 57.0 & 45 & 80 & 46 \\
\formal{} 25\% & 56.2 & 55.3 & 40 & 76 & 49 \\
\nat{} 10\% & 55.0 & 54.3 & 42 & 75 & 45 \\
\nat{} 25\% & 53.7 & 52.6 & 32 & 76 & 49 \\
\bottomrule
\end{tabular}
\end{center}
\end{table}

\section{General and further benchmarks over training seeds}
\label{sec:breadth}

Table~\ref{tab:general-ci} gives the general benchmarks of
Table~\ref{tab:general}, from a separate evaluation, as mean $\pm$ standard deviation over training seeds,
computed as in Appendix~\ref{sec:seed-ci}. Table~\ref{tab:breadth} adds 18
further benchmarks and repeats four general ones for the 25 percent formal
and the 10 percent English mixtures and their content ablations
(Appendix~\ref{sec:ablations-table}). In Table~\ref{tab:general-ci}, LogiQA is the AGIEval version (651 items, normalised accuracy) and differs from the LogiQA of Tables~\ref{tab:general} and~\ref{tab:breadth}, and HellaSwag, PIQA and ARC-Challenge report plain accuracy, so their baselines differ from Table~\ref{tab:general}.

\begin{table}[H]
\caption{General benchmarks for Qwen2.5-7B, gain over the baseline in points, mean $\pm$ standard deviation over training seeds.}
\label{tab:general-ci}
\begin{center}
\footnotesize
\begin{tabular}{lrccccc}
\toprule
Benchmark & Items & Baseline & \formal{} 5\% & \formal{} 25\% & \nat{} 10\% & \nat{} 25\% \\
\midrule
BIG-Bench Hard & 6511 & 64.9 $\pm$ 0.5 & +2.3 $\pm$ 0.2 & +1.7 $\pm$ 0.2 & +2.0 $\pm$ 0.1 & +1.6 \\
HumanEval & 164 & 66.7 $\pm$ 0.4 & -3.3 $\pm$ 0.6 & -4.3 $\pm$ 0.7 & +2.0 $\pm$ 0.9 & -1.1 $\pm$ 0.4 \\
MBPP & 500 & 65.3 $\pm$ 0.2 & -0.2 $\pm$ 0.6 & -0.1 $\pm$ 0.4 & -0.1 $\pm$ 0.3 & +0.8 $\pm$ 0.4 \\
LogiQA & 651 & 35.5 $\pm$ 0.4 & -2.1 $\pm$ 0.8 & +1.4 $\pm$ 1.5 & -0.6 $\pm$ 0.6 & +2.5 \\
ARC-Challenge & 1172 & 49.5 $\pm$ 0.7 & +1.1 $\pm$ 0.8 & -1.6 $\pm$ 0.1 & -1.7 $\pm$ 0.6 & -1.7 \\
GSM8K & 1319 & 77.0 $\pm$ 0.2 & -0.3 $\pm$ 0.4 & +0.1 $\pm$ 0.3 & -0.5 $\pm$ 0.8 & +1.3 \\
HellaSwag & 10042 & 56.7 $\pm$ 0.1 & -0.1 $\pm$ 0.1 & -0.0 $\pm$ 0.0 & +0.0 $\pm$ 0.1 & -0.1 \\
MMLU & 14042 & 70.3 $\pm$ 0.0 & -0.6 $\pm$ 0.1 & -0.6 $\pm$ 0.2 & -0.1 $\pm$ 0.1 & -0.4 \\
PIQA & 1838 & 79.2 $\pm$ 0.1 & -0.3 $\pm$ 0.1 & +0.1 $\pm$ 0.2 & -0.2 $\pm$ 0.1 & +0.0 \\
WinoGrande & 1267 & 71.0 $\pm$ 0.5 & -0.7 $\pm$ 0.4 & +0.5 $\pm$ 0.2 & -0.3 $\pm$ 0.6 & +0.4 \\
\bottomrule
\end{tabular}
\end{center}
\end{table}

\begin{table}[H]
\caption{Further benchmarks for Qwen2.5-7B: baseline and change for the mixtures and their content ablations (abbreviations as in Table~\ref{tab:ablations}), mean $\pm$ standard deviation over training seeds. WikiText reports word perplexity (lower is better), all other entries accuracy or exact match in \%.}
\label{tab:breadth}
\begin{center}
\tiny
\setlength{\tabcolsep}{2pt}
\begin{tabular}{lcccccc}
\toprule
\multicolumn{7}{l}{\formal{} 25\%} \\
Benchmark & Baseline & Deriv. & AO & Shuf. & Proc. & Dolci \\
\midrule
BoolQ & 86.4 $\pm$ 0.1 & -0.1 $\pm$ 0.1 & -0.4 $\pm$ 0.3 & +0.2 $\pm$ 0.1 & +0.2 $\pm$ 0.0 & -0.1 $\pm$ 0.1 \\
RACE & 45.6 $\pm$ 0.2 & -2.1 $\pm$ 0.3 & -0.8 $\pm$ 0.3 & -2.4 $\pm$ 0.3 & -2.1 $\pm$ 0.2 & -1.9 $\pm$ 0.1 \\
SciQ & 96.8 $\pm$ 0.1 & -0.3 $\pm$ 0.1 & -0.4 $\pm$ 0.1 & -0.2 $\pm$ 0.1 & -1.1 $\pm$ 0.3 & +0.0 $\pm$ 0.2 \\
TruthfulQA & 50.3 $\pm$ 0.3 & -0.8 $\pm$ 0.2 & -1.7 $\pm$ 0.3 & -1.2 $\pm$ 0.1 & -0.1 $\pm$ 0.1 & -0.6 $\pm$ 0.2 \\
IFEval & 43.9 $\pm$ 1.7 & -2.0 $\pm$ 1.4 & -1.4 $\pm$ 2.1 & -1.4 $\pm$ 1.4 & -2.7 $\pm$ 0.9 & -1.5 $\pm$ 1.0 \\
TriviaQA & 49.3 $\pm$ 0.2 & +0.9 $\pm$ 0.3 & +1.1 $\pm$ 0.2 & +1.0 $\pm$ 0.2 & -0.2 $\pm$ 0.1 & +0.2 $\pm$ 0.3 \\
NQ-open & 22.0 $\pm$ 0.2 & +0.1 $\pm$ 0.0 & +0.5 $\pm$ 0.0 & +0.3 $\pm$ 0.1 & +0.1 $\pm$ 0.0 & -0.5 $\pm$ 0.0 \\
LAMBADA & 71.9 $\pm$ 0.0 & -0.9 $\pm$ 0.1 & -0.5 $\pm$ 0.2 & -0.9 $\pm$ 0.0 & -0.6 $\pm$ 0.1 & -0.4 $\pm$ 0.1 \\
WikiText word ppl & 8.9 $\pm$ 0.0 & -0.0 $\pm$ 0.0 & +0.0 $\pm$ 0.0 & -0.0 $\pm$ 0.0 & -0.0 $\pm$ 0.0 & -0.0 $\pm$ 0.0 \\
HellaSwag & 73.2 $\pm$ 0.0 & +0.2 $\pm$ 0.3 & -0.1 $\pm$ 0.0 & +0.1 $\pm$ 0.1 & +0.4 $\pm$ 0.1 & +0.3 $\pm$ 0.1 \\
PIQA & 80.5 $\pm$ 0.2 & +0.3 $\pm$ 0.2 & +0.1 $\pm$ 0.2 & +0.5 $\pm$ 0.0 & +0.2 $\pm$ 0.1 & -0.3 $\pm$ 0.2 \\
WinoGrande & 71.0 $\pm$ 0.5 & +0.5 $\pm$ 0.3 & +0.7 $\pm$ 0.8 & +0.7 $\pm$ 0.1 & +0.5 $\pm$ 0.2 & +0.0 $\pm$ 0.3 \\
ARC-E & 73.4 $\pm$ 0.5 & +2.5 $\pm$ 0.2 & +5.9 $\pm$ 0.5 & +1.8 $\pm$ 0.6 & -0.5 $\pm$ 0.9 & -4.1 $\pm$ 2.8 \\
OpenBookQA & 43.7 $\pm$ 0.6 & +0.9 $\pm$ 0.3 & +0.5 $\pm$ 0.2 & +1.3 $\pm$ 0.2 & +0.4 $\pm$ 0.1 & +0.9 $\pm$ 0.1 \\
CommonsenseQA & 82.4 $\pm$ 0.7 & +0.4 $\pm$ 0.1 & +0.8 $\pm$ 0.8 & +1.0 $\pm$ 0.3 & +1.4 $\pm$ 0.4 & +0.4 $\pm$ 0.7 \\
StrategyQA & 71.2 $\pm$ 0.2 & +0.6 $\pm$ 0.2 & +1.4 $\pm$ 0.5 & +0.4 $\pm$ 0.1 & +0.9 $\pm$ 0.3 & +1.4 $\pm$ 0.2 \\
MATH500 & 49.5 $\pm$ 0.3 & -0.9 $\pm$ 0.6 & -0.3 $\pm$ 1.4 & +0.3 $\pm$ 1.1 & +0.7 $\pm$ 1.1 & +1.0 $\pm$ 0.5 \\
LSAT-AR & 24.5 $\pm$ 1.0 & -0.6 $\pm$ 1.8 & +0.3 $\pm$ 0.9 & +1.0 $\pm$ 1.1 & -0.6 $\pm$ 0.9 & -0.7 $\pm$ 0.7 \\
LSAT-LR & 38.8 $\pm$ 0.2 & +0.2 $\pm$ 1.1 & +1.0 $\pm$ 0.6 & +1.1 $\pm$ 0.3 & +2.1 $\pm$ 0.9 & +1.4 $\pm$ 1.6 \\
LogiQA & 36.8 $\pm$ 0.3 & +1.1 $\pm$ 0.7 & +2.0 $\pm$ 0.5 & +2.4 $\pm$ 0.5 & +1.3 $\pm$ 0.2 & +1.5 $\pm$ 1.3 \\
MuSR & 47.9 $\pm$ 0.8 & +1.8 $\pm$ 0.3 & +0.6 $\pm$ 1.0 & +0.7 $\pm$ 0.5 & +0.5 $\pm$ 0.3 & -0.4 $\pm$ 0.7 \\
MMLU formal logic & 56.6 $\pm$ 1.7 & +0.5 $\pm$ 0.0 & -1.9 $\pm$ 0.8 & -3.2 $\pm$ 0.9 & -1.9 $\pm$ 1.6 & -2.4 $\pm$ 2.0 \\
\midrule
\multicolumn{7}{l}{\nat{} 10\%} \\
Benchmark & Baseline & Deriv. & AO & Shuf. & Proc. & Dolci \\
\midrule
BoolQ & 86.4 $\pm$ 0.1 & -0.1 $\pm$ 0.1 & -0.2 $\pm$ 0.3 & -0.1 $\pm$ 0.1 & -0.2 $\pm$ 0.0 & -0.2 $\pm$ 0.1 \\
RACE & 45.6 $\pm$ 0.2 & -1.5 $\pm$ 0.3 & -0.4 $\pm$ 0.3 & -1.0 $\pm$ 0.5 & -1.6 $\pm$ 0.3 & -2.5 $\pm$ 0.2 \\
SciQ & 96.8 $\pm$ 0.1 & -0.0 $\pm$ 0.1 & +0.0 $\pm$ 0.2 & -0.1 $\pm$ 0.2 & -0.3 $\pm$ 0.1 & -0.1 $\pm$ 0.0 \\
TruthfulQA & 50.3 $\pm$ 0.3 & +0.7 $\pm$ 0.4 & +0.3 $\pm$ 0.2 & +0.5 $\pm$ 0.4 & +0.8 $\pm$ 0.2 & -0.2 $\pm$ 0.1 \\
IFEval & 43.9 $\pm$ 1.7 & -0.9 $\pm$ 0.1 & +1.4 $\pm$ 0.6 & -1.5 $\pm$ 1.5 & -1.3 $\pm$ 0.5 & +1.0 $\pm$ 1.6 \\
TriviaQA & 49.3 $\pm$ 0.2 & -0.4 $\pm$ 0.1 & +0.3 $\pm$ 0.1 & -0.5 $\pm$ 0.1 & -0.1 $\pm$ 0.2 & -0.9 $\pm$ 0.2 \\
NQ-open & 22.0 $\pm$ 0.2 & +0.2 $\pm$ 0.1 & +0.1 $\pm$ 0.1 & +0.2 $\pm$ 0.2 & +0.2 $\pm$ 0.1 & -0.8 $\pm$ 0.0 \\
LAMBADA & 71.9 $\pm$ 0.0 & -0.7 $\pm$ 0.2 & -0.6 $\pm$ 0.0 & -0.7 $\pm$ 0.0 & -0.7 $\pm$ 0.0 & -0.5 $\pm$ 0.0 \\
WikiText word ppl & 8.9 $\pm$ 0.0 & -0.0 $\pm$ 0.0 & -0.0 $\pm$ 0.0 & -0.0 $\pm$ 0.0 & -0.0 $\pm$ 0.0 & -0.0 $\pm$ 0.0 \\
HellaSwag & 73.2 $\pm$ 0.0 & +0.3 $\pm$ 0.1 & +0.1 $\pm$ 0.1 & +0.3 $\pm$ 0.0 & +0.1 $\pm$ 0.1 & -0.2 $\pm$ 0.2 \\
PIQA & 80.5 $\pm$ 0.2 & +0.3 $\pm$ 0.1 & +0.6 $\pm$ 0.2 & +0.3 $\pm$ 0.1 & +0.2 $\pm$ 0.1 & +0.1 $\pm$ 0.1 \\
WinoGrande & 71.0 $\pm$ 0.5 & -0.3 $\pm$ 0.6 & -0.9 $\pm$ 0.9 & +0.0 $\pm$ 0.0 & -0.2 $\pm$ 0.1 & -0.8 $\pm$ 0.3 \\
ARC-E & 73.4 $\pm$ 0.5 & +2.8 $\pm$ 0.1 & +5.0 $\pm$ 0.6 & +2.6 $\pm$ 0.3 & +4.1 $\pm$ 0.7 & -3.0 $\pm$ 3.6 \\
OpenBookQA & 43.7 $\pm$ 0.6 & +0.6 $\pm$ 0.4 & +0.5 $\pm$ 0.2 & +0.5 $\pm$ 0.5 & +0.3 $\pm$ 0.5 & +0.4 $\pm$ 0.3 \\
CommonsenseQA & 82.4 $\pm$ 0.7 & -1.0 $\pm$ 0.8 & +0.5 $\pm$ 1.1 & -0.7 $\pm$ 0.2 & +0.7 $\pm$ 0.6 & +0.8 $\pm$ 0.0 \\
StrategyQA & 71.2 $\pm$ 0.2 & -2.4 $\pm$ 1.2 & -0.4 $\pm$ 0.9 & -2.9 $\pm$ 0.5 & -1.2 $\pm$ 0.6 & +0.8 $\pm$ 0.5 \\
MATH500 & 49.5 $\pm$ 0.3 & -2.1 $\pm$ 1.1 & -0.5 $\pm$ 0.9 & -2.1 $\pm$ 0.4 & -0.9 $\pm$ 0.5 & -0.8 $\pm$ 0.3 \\
LSAT-AR & 24.5 $\pm$ 1.0 & +0.7 $\pm$ 0.0 & +1.2 $\pm$ 0.4 & -0.3 $\pm$ 1.6 & +0.1 $\pm$ 1.0 & +1.3 $\pm$ 0.7 \\
LSAT-LR & 38.8 $\pm$ 0.2 & -1.1 $\pm$ 0.1 & -1.2 $\pm$ 0.8 & -0.3 $\pm$ 0.3 & +0.7 $\pm$ 1.1 & -1.4 $\pm$ 0.1 \\
LogiQA & 36.8 $\pm$ 0.3 & +1.7 $\pm$ 0.4 & +1.7 $\pm$ 1.5 & +1.6 $\pm$ 0.5 & +2.2 $\pm$ 1.0 & +0.8 $\pm$ 0.8 \\
MuSR & 47.9 $\pm$ 0.8 & -0.9 $\pm$ 0.2 & +0.5 $\pm$ 0.5 & -0.4 $\pm$ 0.4 & +0.4 $\pm$ 0.5 & -0.4 $\pm$ 0.2 \\
MMLU formal logic & 56.6 $\pm$ 1.7 & -1.9 $\pm$ 0.8 & -1.6 $\pm$ 0.5 & -0.5 $\pm$ 1.2 & -4.0 $\pm$ 2.0 & -0.8 $\pm$ 0.9 \\
\bottomrule
\end{tabular}
\end{center}
\end{table}

\section{Content ablations with all benchmarks}
\label{sec:ablations-table}

Table~\ref{tab:ablations-full} extends Table~\ref{tab:ablations} with standard
deviations over seeds and further benchmarks. Each ablation replaces the same
rows of the instruction mixture as the formal or English mixture it is listed under. In the answer-only ablation (AO) the
derivations are removed and the problems and answers kept, in the shuffled ablation
the lines of each derivation are permuted with the conclusion kept last, the
procedural ablation consists of traces of column addition, selection sort, base
conversion and run-length encoding with the same number of tokens and the same
rendering, and
the Dolci ablation of further reasoning examples from the instruction corpus. The tracking subtasks happen to have the same baseline as BIG-Bench Hard (64.9). ARC-C is scored by normalised accuracy here and by plain accuracy in Table~\ref{tab:general-ci}, where its changes are negative. ProofWriter MC takes the answer with the highest log-likelihood among true, false and unknown.

\begin{table}[H]
\caption{Content ablations on Qwen2.5-7B with all benchmarks: baseline accuracy and change over it, mean $\pm$ standard deviation over training seeds.}
\label{tab:ablations-full}
\begin{center}
\tiny
\setlength{\tabcolsep}{2pt}
\begin{tabular}{lccccccc}
\toprule
\multicolumn{7}{l}{\formal{} 25\%} \\
Benchmark & Baseline & Deriv. & AO & Shuf. & Proc. & Dolci \\
\midrule
ProofWriter & 40.2 & +11.6 $\pm$ 0.2 & +4.4 $\pm$ 0.3 & +13.0 $\pm$ 1.0 & +8.5 $\pm$ 0.9 & +2.1 $\pm$ 0.7 \\
ProofWriter CoT & 42.5 & +11.4 $\pm$ 1.6 & +4.9 $\pm$ 3.6 & +9.2 $\pm$ 2.0 & +6.6 $\pm$ 1.3 & +0.5 $\pm$ 0.5 \\
ProofWriter MC & 39.7 & +13.3 $\pm$ 0.2 & +7.8 $\pm$ 0.4 & +15.5 $\pm$ 1.1 & +11.4 $\pm$ 0.6 & +3.4 $\pm$ 3.1 \\
\branchproof{} CoT & 12.1 & +19.9 $\pm$ 2.2 & +13.9 $\pm$ 1.8 & +30.9 $\pm$ 2.1 & -0.5 $\pm$ 2.3 & -3.9 $\pm$ 2.4 \\
FOLIO & 51.4 & +4.3 $\pm$ 0.5 & +1.5 $\pm$ 0.8 & +5.3 $\pm$ 1.0 & +3.9 $\pm$ 0.3 & +1.8 $\pm$ 0.0 \\
BBH & 64.9 & +1.7 $\pm$ 0.2 & +0.9 $\pm$ 0.2 & +0.8 $\pm$ 0.2 & +1.9 $\pm$ 0.3 & +0.8 $\pm$ 0.2 \\
BBH tracking & 64.9 & +8.3 $\pm$ 0.6 & +3.5 $\pm$ 1.2 & +1.6 $\pm$ 1.3 & +7.2 $\pm$ 0.2 & +4.7 $\pm$ 0.7 \\
Web of lies & 85.5 & +12.7 $\pm$ 0.2 & +4.9 $\pm$ 0.4 & +13.3 $\pm$ 0.0 & +5.9 $\pm$ 1.6 & -0.8 $\pm$ 0.6 \\
GSM8K & 77.0 & +0.1 $\pm$ 0.3 & +0.6 $\pm$ 0.3 & -0.1 $\pm$ 0.8 & +1.0 $\pm$ 1.0 & -1.2 $\pm$ 0.4 \\
MMLU & 70.3 & -0.6 $\pm$ 0.2 & -0.7 $\pm$ 0.3 & -0.3 $\pm$ 0.1 & -0.7 $\pm$ 0.0 & -0.0 $\pm$ 0.1 \\
ARC-C & 49.6 & +0.9 $\pm$ 0.6 & +3.4 $\pm$ 0.2 & +0.5 $\pm$ 0.2 & -0.9 $\pm$ 0.7 & -0.5 $\pm$ 0.8 \\
HumanEval & 66.7 & -4.3 $\pm$ 0.7 & -2.8 $\pm$ 1.3 & -1.8 $\pm$ 0.4 & -3.3 $\pm$ 1.2 & -1.8 $\pm$ 0.9 \\
MBPP & 65.3 & -0.1 $\pm$ 0.4 & +0.8 $\pm$ 0.3 & +0.0 $\pm$ 0.2 & +0.5 $\pm$ 0.5 & +0.6 $\pm$ 0.4 \\
MATH500 & 49.5 & -0.9 $\pm$ 0.6 & -0.3 $\pm$ 1.4 & +0.3 $\pm$ 1.1 & +0.7 $\pm$ 1.1 & +1.0 $\pm$ 0.5 \\
IFEval & 43.9 & -2.0 $\pm$ 1.4 & -1.4 $\pm$ 2.1 & -1.4 $\pm$ 1.4 & -2.7 $\pm$ 0.9 & -1.5 $\pm$ 1.0 \\
\midrule
\multicolumn{7}{l}{\nat{} 10\%} \\
Benchmark & Baseline & Deriv. & AO & Shuf. & Proc. & Dolci \\
\midrule
ProofWriter & 40.2 & +9.1 $\pm$ 0.6 & +4.0 $\pm$ 1.0 & +13.0 $\pm$ 0.3 & +8.7 $\pm$ 0.3 & +0.6 $\pm$ 0.4 \\
ProofWriter CoT & 42.5 & +0.4 $\pm$ 3.0 & +5.7 $\pm$ 0.9 & -3.8 $\pm$ 2.9 & +1.1 $\pm$ 3.4 & -3.2 $\pm$ 1.9 \\
ProofWriter MC & 39.7 & +12.0 $\pm$ 0.1 & +7.4 $\pm$ 1.1 & +17.3 $\pm$ 0.3 & +11.7 $\pm$ 0.6 & -3.0 $\pm$ 3.4 \\
\branchproof{} CoT & 12.1 & +73.3 $\pm$ 4.6 & +16.2 $\pm$ 2.9 & +36.4 $\pm$ 1.4 & -0.6 $\pm$ 2.6 & -2.2 $\pm$ 0.0 \\
FOLIO & 51.4 & +3.6 $\pm$ 0.8 & +2.8 $\pm$ 1.3 & +3.6 $\pm$ 0.8 & +3.9 $\pm$ 0.8 & +1.6 $\pm$ 0.7 \\
BBH & 64.9 & +2.0 $\pm$ 0.1 & +1.6 $\pm$ 0.4 & +1.1 $\pm$ 0.3 & +1.9 $\pm$ 0.1 & +0.8 $\pm$ 0.1 \\
BBH tracking & 64.9 & +6.5 $\pm$ 0.5 & +5.2 $\pm$ 1.3 & +1.7 $\pm$ 1.3 & +7.4 $\pm$ 0.7 & +5.0 $\pm$ 0.8 \\
Web of lies & 85.5 & +2.0 $\pm$ 1.2 & +3.9 $\pm$ 1.3 & +4.9 $\pm$ 1.4 & +4.7 $\pm$ 0.6 & +3.6 $\pm$ 0.8 \\
GSM8K & 77.0 & -0.5 $\pm$ 0.8 & +0.2 $\pm$ 0.6 & -0.7 $\pm$ 1.5 & +0.1 $\pm$ 0.5 & -0.9 $\pm$ 0.5 \\
MMLU & 70.3 & -0.1 $\pm$ 0.1 & -0.0 $\pm$ 0.1 & -0.1 $\pm$ 0.0 & +0.2 $\pm$ 0.3 & +0.0 $\pm$ 0.1 \\
ARC-C & 49.6 & +0.3 $\pm$ 0.5 & +2.7 $\pm$ 0.5 & +0.5 $\pm$ 0.3 & +1.6 $\pm$ 0.5 & -0.9 $\pm$ 0.4 \\
HumanEval & 66.7 & +2.0 $\pm$ 0.9 & -1.6 $\pm$ 0.4 & +1.8 $\pm$ 0.4 & -1.4 $\pm$ 0.6 & -1.2 $\pm$ 0.7 \\
MBPP & 65.3 & -0.1 $\pm$ 0.3 & -0.6 $\pm$ 0.2 & +0.3 $\pm$ 0.5 & -0.5 $\pm$ 0.4 & +0.3 $\pm$ 0.6 \\
MATH500 & 49.5 & -2.1 $\pm$ 1.1 & -0.5 $\pm$ 0.9 & -2.1 $\pm$ 0.4 & -0.9 $\pm$ 0.5 & -0.8 $\pm$ 0.3 \\
IFEval & 43.9 & -0.9 $\pm$ 0.1 & +1.4 $\pm$ 0.6 & -1.5 $\pm$ 1.5 & -1.3 $\pm$ 0.5 & +1.0 $\pm$ 1.6 \\
\bottomrule
\end{tabular}
\end{center}
\end{table}

\section{Comparison with FLD}
\label{sec:fld}

The FLD mixture keeps the 90{,}000 instruction rows of the \nat{} 10\% mixture
and adds 10{,}000 examples from FLD.v2 \citep{morishita2023fld}, which state
facts and a hypothesis in English and label the hypothesis proved, disproved
or unknown. Each example is rendered in the same format as our derivations,
with the facts used by the proof as premises and the proof steps of FLD as
derivation lines. Table~\ref{tab:fld} compares both mixtures with the
baseline.

\begin{table}[H]
\caption{FLD and the \nat{} 10\% mixture on Qwen2.5-7B, change over the baseline in points, means over training seeds.}
\label{tab:fld}
\begin{center}
\small
\begin{tabular}{lccc}
\toprule
Benchmark & Baseline & \nat{} 10\% & FLD \\
\midrule
ProofWriter & 40.2 & +9.1 & +4.3 \\
ProofWriter MC & 39.7 & +12.0 & -1.8 \\
ProofWriter CoT & 42.5 & +0.4 & +12.3 \\
\branchproof{} CoT & 12.1 & +73.3 & -6.3 \\
FOLIO & 51.4 & +3.6 & +0.8 \\
BBH & 64.9 & +2.0 & +0.7 \\
BBH tracking & 64.9 & +6.5 & +6.2 \\
Web of lies & 85.5 & +2.0 & -5.1 \\
GSM8K & 77.0 & -0.5 & -2.1 \\
MMLU & 70.3 & -0.1 & +0.2 \\
ARC-C & 49.6 & +0.3 & +2.8 \\
IFEval & 43.9 & -0.9 & -1.4 \\
HumanEval & 66.7 & +2.0 & -0.8 \\
MBPP & 65.3 & -0.1 & +0.5 \\
\bottomrule
\end{tabular}
\end{center}
\end{table}

\section{Answer distribution across models}
\label{sec:prior-runs}

For each model we compute, on the 500 items of ProofWriter depth 3, the
label bias $\max_{\ell}(\hat p_\ell - p_\ell)$, the largest difference between a
predicted label share and its gold share over the labels true, false and unknown, in
percentage points. Table~\ref{tab:prior-runs} lists the change of this bias
and of accuracy for the model families of Tables~\ref{tab:family}
and~\ref{tab:corpus} and for OLMoE-1B-7B. The Qwen2.5-7B rows are those of Table~\ref{tab:corpus}, and the other rows come from an earlier set
of runs with their own baselines (for example 37.6 against 33.3
percent for Llama-3.1-8B and 44.4 against 45.8 for OLMo-2-7B), and for the
formal mixture on Llama-3.1-8B the change of accuracy has the opposite sign
($-8.2$ here against $+3.0$ in Table~\ref{tab:family}), and repeated configurations differ by up to 11.2 points. The per-item
predictions of these runs were not retained, so the analysis could not be
repeated on the runs of Table~\ref{tab:family}. Accuracy rises for every model and
mixture with a falling bias and falls for every one with a rising bias
(Pearson $r=-0.73$). This correlation is partly coupled by construction,
since a smaller bias bounds the errors that a label preference causes. The bias of the untrained model does not predict the gain
($r=0.34$). Before Qwen2.5-Math-7B and Qwen2.5-Coder-7B were trained, we stated
the expectation that a falling bias comes with a gain in accuracy and a rising
bias with a loss. As Table~\ref{tab:prior-oos} shows, the expectation
holds for both mixtures on the Coder model and for the English mixture on the
Math model, whereas it fails for the formal mixture on the Math model. The label bias in Table~\ref{tab:prior-oos} is computed per seed before averaging, so it differs from the bias of the mean shares. Table~\ref{tab:specialist} gives the full benchmark results of these
two models, where MATH500 is scored with math-verify.

\begin{table}[H]
\caption{Label bias of each baseline and change in bias and ProofWriter depth-3 accuracy, in points. F5 and E10 denote the \formal{} 5\% and \nat{} 10\% mixtures.}
\label{tab:prior-runs}
\begin{center}
\footnotesize
\begin{tabular}{lllcrr}
\toprule
Model & Corpus & Mixture & Baseline bias & $\Delta$ bias & $\Delta$ accuracy \\
\midrule
Qwen2.5-7B & Dolci & F5 & 36.9 & -18.8 & +10.7 \\
Qwen2.5-3B & Dolci & F5 & 52.2 & -0.2 & +3.4 \\
Llama-3.1-8B & Dolci & F5 & 26.8 & +21.2 & -8.2 \\
Llama-3.1-8B & Dolci & E10 & 26.8 & -21.4 & +11.6 \\
OLMo-2-7B & Dolci & F5 & 8.6 & +37.6 & -9.6 \\
OLMoE-1B-7B & Dolci & F5 & 28.8 & +16.6 & -26.2 \\
OLMoE-1B-7B & Dolci & E10 & 28.8 & +19.0 & -33.0 \\
Qwen2.5-7B & Tulu3 & F5 & 39.6 & -11.8 & +2.8 \\
\bottomrule
\end{tabular}
\end{center}
\end{table}

\begin{table}[H]
\caption{Predicted label shares (false/true/unknown, \%) and accuracy on ProofWriter depth 3 for two further models, means over training seeds, with changes as mean $\pm$ standard deviation.}
\label{tab:prior-oos}
\begin{center}
\scriptsize
\begin{tabular}{llccrrc}
\toprule
Model & Mixture & Baseline shares & Trained shares & $\Delta$ bias & $\Delta$ acc. & Expected sign \\
\midrule
Qwen2.5-Math-7B & F5 & 44.3/44.4/11.3 & 40.9/56.2/2.9 & +10.5 $\pm$ 6.1 & +3.3 $\pm$ 1.8 & no \\
Qwen2.5-Math-7B & E10 & 44.3/44.4/11.3 & 46.9/43.2/9.8 & -1.8 $\pm$ 2.3 & +4.9 $\pm$ 4.4 & yes \\
Qwen2.5-Coder-7B & F5 & 31.0/62.5/6.5 & 55.4/42.7/1.9 & -10.1 $\pm$ 0.7 & +14.9 $\pm$ 0.4 & yes \\
Qwen2.5-Coder-7B & E10 & 31.0/62.5/6.5 & 33.2/60.3/6.5 & -2.2 $\pm$ 0.6 & +1.7 $\pm$ 0.1 & yes \\
\bottomrule
\end{tabular}
\end{center}
\end{table}

\begin{table}[H]
\caption{Qwen2.5-Math-7B and Qwen2.5-Coder-7B with 5\% formal or 10\% English derivations: baseline accuracy and change over it, mean $\pm$ standard deviation over training seeds.}
\label{tab:specialist}
\begin{center}
\scriptsize
\setlength{\tabcolsep}{3pt}
\begin{tabular}{lcccccc}
\toprule
 & \multicolumn{3}{c}{Qwen2.5-Math-7B} & \multicolumn{3}{c}{Qwen2.5-Coder-7B} \\
\cmidrule(lr){2-4}\cmidrule(lr){5-7}
Benchmark & Baseline & \formal{} 5\% & \nat{} 10\% & Baseline & \formal{} 5\% & \nat{} 10\% \\
\midrule
ProofWriter & 53.0 $\pm$ 0.1 & +1.4 $\pm$ 0.9 & +4.4 $\pm$ 0.1 & 45.3 $\pm$ 0.5 & +9.2 $\pm$ 0.6 & +2.7 $\pm$ 0.8 \\
ProofWriter CoT & 47.4 $\pm$ 0.4 & -3.7 $\pm$ 2.2 & -4.5 $\pm$ 0.3 & 39.7 $\pm$ 0.7 & +3.6 $\pm$ 2.1 & -2.3 $\pm$ 1.2 \\
ProofWriter MC & 52.7 $\pm$ 3.5 & +3.5 $\pm$ 3.6 & +2.5 $\pm$ 4.2 & 48.4 $\pm$ 0.2 & +7.1 $\pm$ 0.1 & +2.0 $\pm$ 0.7 \\
\branchproof{} CoT & 11.2 $\pm$ 2.5 & +15.9 $\pm$ 0.5 & +50.7 $\pm$ 2.7 & 12.2 $\pm$ 1.3 & +41.7 $\pm$ 5.5 & +64.1 $\pm$ 5.2 \\
FOLIO & 46.6 $\pm$ 1.7 & +1.5 $\pm$ 1.4 & +0.7 $\pm$ 2.4 & 55.4 $\pm$ 0.3 & +1.5 $\pm$ 0.7 & -0.7 $\pm$ 0.3 \\
GPQA-Diamond & 39.1 $\pm$ 1.8 & -2.8 $\pm$ 1.8 & -2.0 $\pm$ 2.9 & 33.6 $\pm$ 0.4 & +1.0 $\pm$ 0.0 & +1.8 $\pm$ 1.1 \\
BBH & 67.6 $\pm$ 0.3 & +0.3 $\pm$ 0.6 & +0.0 $\pm$ 0.2 & 67.6 $\pm$ 0.2 & +0.1 $\pm$ 0.3 & +0.7 $\pm$ 0.1 \\
Web of lies & 100.0 $\pm$ 0.0 & +0.0 $\pm$ 0.0 & +0.0 $\pm$ 0.0 & 94.4 $\pm$ 0.0 & +1.4 $\pm$ 0.3 & -0.6 $\pm$ 0.3 \\
BBH tracking & 91.3 $\pm$ 0.1 & -1.3 $\pm$ 0.1 & +1.3 $\pm$ 0.5 & 79.2 $\pm$ 0.4 & +4.2 $\pm$ 1.0 & +3.2 $\pm$ 0.8 \\
GSM8K & 83.7 $\pm$ 0.1 & -0.0 $\pm$ 0.1 & +0.5 $\pm$ 0.3 & 78.4 $\pm$ 0.7 & -2.0 $\pm$ 0.3 & +1.3 $\pm$ 1.2 \\
MMLU & 57.9 $\pm$ 0.1 & -0.0 $\pm$ 0.2 & -1.0 $\pm$ 0.1 & 65.2 $\pm$ 0.0 & -0.2 $\pm$ 0.0 & -0.1 $\pm$ 0.1 \\
HumanEval & 37.8 $\pm$ 0.9 & -1.8 $\pm$ 3.4 & +3.7 $\pm$ 1.7 & 69.5 $\pm$ 0.0 & -4.0 $\pm$ 0.4 & -6.1 $\pm$ 0.9 \\
MBPP & 58.2 $\pm$ 0.6 & -0.1 $\pm$ 1.3 & -0.1 $\pm$ 0.7 & 71.8 $\pm$ 0.0 & -0.8 $\pm$ 0.3 & -1.1 $\pm$ 0.1 \\
MATH500 & 57.6 $\pm$ 1.1 & +1.0 $\pm$ 1.7 & +0.0 $\pm$ 0.0 & 48.7 $\pm$ 0.1 & -0.9 $\pm$ 1.0 & -2.6 $\pm$ 0.6 \\
IFEval & 38.4 $\pm$ 0.5 & +0.7 $\pm$ 0.8 & +0.6 $\pm$ 0.8 & 38.2 $\pm$ 0.1 & +2.7 $\pm$ 0.1 & +3.0 $\pm$ 0.3 \\
\bottomrule
\end{tabular}
\end{center}
\end{table}

\section{HumanEval on Qwen2.5-Coder-7B with code rows kept}
\label{sec:coder-codekeep}
Table~\ref{tab:coder-codekeep} compares the English mixture at 10 percent and
the \formal{} mixture at 5 percent on Qwen2.5-Coder-7B with four further
mixtures. In the first two, the derivations replace randomly drawn rows without
code, so that every code row of the baseline is kept. Rows are counted as code
rows if they contain a code fence, programming keywords or the name of a
programming language. In the third, the 10k English derivations are added to the
100k baseline rows, and in the fourth, 10k further Dolci rows are added, which
gives a baseline of the same size for the third mixture. The baseline and all six mixtures were
evaluated with the same settings, which for the baseline and the mixtures with random
replacement gives a second evaluation of the checkpoints of Tables~\ref{tab:prior-oos} and~\ref{tab:specialist}. The two evaluations differ by up to 1.2 points in the gains (ProofWriter depth 3 with \nat{} 10\%: $+1.7$ and $+2.9$, HumanEval with \formal{} 5\%: $-4.0$ and $-4.7$), which we take as the evaluation noise on this model. ProofWriter in Table~\ref{tab:coder-codekeep} is the mean over depths 0 to 5 without chain of thought.

Keeping the code rows reduces the HumanEval loss from 6.7 to 1.4 points for the
English mixture and from 4.7 to 3.1 points for the \formal{} mixture. Adding the
English derivations costs 1.8 points on HumanEval, compared with 3.5 points for
adding the same number of Dolci rows. MBPP stays within 0.9 points of the
baseline in all six mixtures. The \formal{} mixture with code rows kept still
gains 6.1 points on ProofWriter and 10.1 points at depth 3. On this model
ProofWriter also rises by 2.4 points after adding 10k Dolci rows, so for the
English mixtures the ProofWriter columns do not separate the effect of the
derivations from that of further instruction data.

\begin{table}[H]
\caption{Qwen2.5-Coder-7B with code rows kept: baseline accuracy and change over it, mean $\pm$ standard deviation over training seeds.}
\label{tab:coder-codekeep}
\begin{center}
\scriptsize
\setlength{\tabcolsep}{3pt}
\begin{tabular}{llcccc}
\toprule
Mixture & Rows & HumanEval & MBPP & ProofWriter & ProofWriter depth 3 \\
\midrule
Baseline & 100k & 70.1 $\pm$ 1.1 & 71.5 $\pm$ 0.3 & 45.6 $\pm$ 0.8 & 45.0 $\pm$ 1.2 \\
\nat{} 10\%, random rows replaced & 100k & -6.7 $\pm$ 0.6 & -0.9 $\pm$ 0.5 & +2.8 $\pm$ 0.6 & +2.9 $\pm$ 0.3 \\
\nat{} 10\%, only rows without code replaced & 100k & -1.4 $\pm$ 2.0 & +0.7 $\pm$ 0.9 & +0.4 $\pm$ 0.7 & +2.5 $\pm$ 0.2 \\
\formal{} 5\%, random rows replaced & 100k & -4.7 $\pm$ 1.3 & -0.4 $\pm$ 0.3 & +9.3 $\pm$ 0.4 & +14.9 $\pm$ 0.8 \\
\formal{} 5\%, only rows without code replaced & 100k & -3.1 $\pm$ 1.2 & +0.2 $\pm$ 0.5 & +6.1 $\pm$ 0.8 & +10.1 $\pm$ 0.9 \\
\nat{} derivations added & 110k & -1.8 $\pm$ 1.6 & -0.3 $\pm$ 0.9 & -2.5 $\pm$ 1.3 & -1.0 $\pm$ 1.6 \\
Dolci rows added & 110k & -3.5 $\pm$ 2.1 & +0.8 $\pm$ 0.0 & +2.4 $\pm$ 1.6 & +2.5 $\pm$ 3.2 \\
\bottomrule
\end{tabular}
\end{center}
\end{table}
\end{revblock}

\begin{revblock}
\section{Reinforcement learning after supervised fine-tuning}
\label{sec:grpo}
To test whether the effects of the derivations persist through a subsequent
reinforcement learning stage, we train the Qwen2.5-7B models of the baseline
mixture, the \formal{} mixture at 25 percent and the \nat{} mixture at 10 percent
with GRPO \citep{shao2024deepseekmath} on math word problems. The prompts are the
7{,}473 training problems of GSM8K and the same number of single-turn math
problems with numeric answers from the RL split of Dolci. The reward is 1 if the
last boxed expression of the completion equals the reference answer and 0
otherwise, so it is not specific to deduction. Each step uses 32
prompts with eight completions each at temperature 1, completions of up to 4{,}096
tokens, learning rate $10^{-6}$ with 10 warmup steps, no KL penalty and 500
steps. Each mixture has three GRPO runs, two from two supervised models and one more
from the first of them with another GRPO seed. The training reward rises from about 0.5 to about 0.6 in all nine runs.

After GRPO (Table~\ref{tab:grpo}), the \formal{} mixture
remains 10.6 points above the baseline on ProofWriter and the \nat{} mixture 8.3
points, close to the gaps after supervised fine-tuning. The gains on FOLIO, web
of lies and object tracking also remain. GRPO raises ProofWriter with chain of
thought by 15.2 points for the baseline, and all three mixtures end between 60.7
and 62.3 percent, so the gain of the \formal{} mixture on this metric disappears.
\branchproof{} CoT falls for every mixture, and the \formal{} and \nat{} mixtures stay
13.2 and 51.3 points above the baseline. GSM8K rises by about 3 points for the baseline and the
\nat{} mixture, whereas for the \formal{} mixture one of the three runs ends at 71.0 and
the other two at 77.9 and 80.8. IFEval rises by 20 to 23 points for all mixtures. In Table~\ref{tab:grpo} ProofWriter is the mean over depths 0 to 5, and the SFT columns are evaluated with the suites of the GRPO models, so they differ from Tables~\ref{tab:main} and~\ref{tab:ablations}.

\begin{table}[H]
\caption{Qwen2.5-7B before and after GRPO on math problems: baseline accuracy and change over it, mean $\pm$ standard deviation over runs.}
\label{tab:grpo}
\begin{center}
\scriptsize
\setlength{\tabcolsep}{3pt}
\begin{tabular}{lcccccc}
\toprule
 & \multicolumn{2}{c}{Baseline} & \multicolumn{2}{c}{\formal{} 25\%} & \multicolumn{2}{c}{\nat{} 10\%} \\
\cmidrule(lr){2-3}\cmidrule(lr){4-5}\cmidrule(lr){6-7}
Benchmark & SFT & GRPO & SFT & GRPO & SFT & GRPO \\
\midrule
ProofWriter & 40.4 $\pm$ 0.1 & 42.0 $\pm$ 2.2 & +10.9 $\pm$ 0.6 & +10.6 $\pm$ 2.5 & +9.6 $\pm$ 0.8 & +8.3 $\pm$ 3.9 \\
ProofWriter CoT & 45.5 $\pm$ 1.2 & 60.7 $\pm$ 4.9 & +7.9 $\pm$ 1.4 & +0.3 $\pm$ 5.4 & -2.9 $\pm$ 3.3 & +1.6 $\pm$ 6.8 \\
ProofWriter MC & 41.1 $\pm$ 1.8 & 44.4 $\pm$ 3.2 & +12.1 $\pm$ 1.8 & +9.4 $\pm$ 3.7 & +10.9 $\pm$ 2.3 & +8.3 $\pm$ 5.4 \\
\branchproof{} CoT & 11.5 $\pm$ 1.2 & 7.1 $\pm$ 2.8 & +17.6 $\pm$ 0.6 & +13.2 $\pm$ 3.7 & +75.8 $\pm$ 10.5 & +51.3 $\pm$ 3.7 \\
FOLIO & 52.7 $\pm$ 1.4 & 51.9 $\pm$ 1.0 & +2.5 $\pm$ 1.4 & +3.9 $\pm$ 2.1 & +1.7 $\pm$ 1.0 & +2.8 $\pm$ 2.1 \\
BBH & 65.0 $\pm$ 0.2 & 66.0 $\pm$ 0.5 & +1.7 $\pm$ 0.7 & +1.4 $\pm$ 0.8 & +1.8 $\pm$ 0.2 & +1.6 $\pm$ 0.6 \\
Web of lies & 87.2 $\pm$ 1.7 & 85.6 $\pm$ 0.4 & +11.0 $\pm$ 1.4 & +12.9 $\pm$ 0.2 & +1.8 $\pm$ 2.5 & +2.3 $\pm$ 0.8 \\
BBH tracking & 66.0 $\pm$ 0.4 & 69.4 $\pm$ 2.2 & +7.4 $\pm$ 1.6 & +6.1 $\pm$ 1.5 & +6.1 $\pm$ 0.1 & +5.4 $\pm$ 2.1 \\
GSM8K & 76.2 $\pm$ 0.4 & 79.3 $\pm$ 1.5 & +1.3 $\pm$ 1.2 & -2.7 $\pm$ 6.6 & -0.6 $\pm$ 0.2 & -0.3 $\pm$ 1.8 \\
MMLU & 70.5 $\pm$ 0.2 & 69.6 $\pm$ 1.6 & -0.6 $\pm$ 0.1 & +0.3 $\pm$ 1.5 & -0.1 $\pm$ 0.1 & -0.1 $\pm$ 2.3 \\
ARC-Challenge & 50.0 $\pm$ 0.1 & 50.3 $\pm$ 1.1 & +1.2 $\pm$ 0.2 & +1.7 $\pm$ 1.0 & -0.1 $\pm$ 0.8 & -0.7 $\pm$ 1.5 \\
HumanEval & 64.9 $\pm$ 1.3 & 68.7 $\pm$ 3.1 & -1.8 $\pm$ 0.9 & -3.7 $\pm$ 7.3 & +2.7 $\pm$ 3.0 & +2.4 $\pm$ 2.7 \\
MBPP & 64.4 $\pm$ 0.0 & 65.3 $\pm$ 0.8 & +1.0 $\pm$ 0.8 & +0.9 $\pm$ 0.3 & +0.8 $\pm$ 0.3 & -0.1 $\pm$ 1.2 \\
IFEval & 42.8 $\pm$ 1.2 & 64.3 $\pm$ 2.9 & -0.9 $\pm$ 0.5 & -2.1 $\pm$ 1.4 & -0.4 $\pm$ 0.5 & +0.9 $\pm$ 5.5 \\
\bottomrule
\end{tabular}
\end{center}
\end{table}
\end{revblock}